\pdfoutput=1
\documentclass[11pt,pmlr]{jmlr}
\usepackage{times}
\usepackage{mathtools}
\usepackage{booktabs}
\usepackage{array}
\usepackage{tikz}
\usepackage{microtype}
\usepackage{bookmark}

\allowdisplaybreaks[1]

\makeatletter
\def\@titlefoot{}
\def\ps@jmlrtps{%
 \let\@mkboth\@gobbletwo
 \def\@oddhead{}%
 \let\@evenhead\@oddhead
 \def\@oddfoot{}%
 \let\@evenfoot\@oddfoot
}
\def\jmlrpostauthor{\@endauthor\egroup\par\vskip\aftermaketitskip}
\makeatother

\newtheorem{assumption}{Assumption}
\renewenvironment{proof}[1][\proofname]{%
 \par\noindent{\bfseries\upshape #1\ }%
}{\jmlrQED}

\newcommand{\expertpoint}{expert point}

\newcommand{\playedpoint}{output}
\newcommand{\surrogate}{surrogate function}
\newcommand{\movementcost}{switching cost}
\newcommand{\master}{meta algorithm}

\newcommand{\densefamily}{dense expert arrangement}
\newcommand{\sparsefamily}{sparse expert arrangement}
\newcommand{\comparisonsequence}{comparator sequence}
\newcommand{\auxiliarysequence}{auxiliary comparator sequence}
\newcommand{\dynamicregret}{dynamic regret with switching cost}

\newcommand{\X}{\mathcal{X}}
\newcommand{\E}{\mathbb{E}}
\newcommand{\R}{\mathbb{R}}
\newcommand{\regret}{\mathcal{R}}
\newcommand{\SAregret}{\mathrm{SA}\text{-}\mathcal{R}}
\DeclareMathOperator{\Var}{Var}
\DeclareMathOperator{\TV}{TV}
\DeclareMathOperator{\KL}{KL}

\DeclareMathOperator*{\argmin}{arg\,min}
\DeclarePairedDelimiter{\norm}{\lVert}{\rVert}
\DeclarePairedDelimiter{\inner}{\langle}{\rangle}

\title[Smoothed Online Learning with Strongly Convex Losses]{Smoothed Online Learning with Strongly Convex Losses}
\author[Li and Zhang]{%
 \Name{Hengyi Li} \Email{lihengyi@lamda.nju.edu.cn}\\
 \Name{Lijun Zhang\nametag{\thanks{Corresponding author.}}} \Email{zhanglj@lamda.nju.edu.cn}\\
 \addr State Key Laboratory for Novel Software Technology, Nanjing University\\
 School of Artificial Intelligence, Nanjing University%
}

\begin{document}
\maketitle
\begin{abstract}
Smoothed online learning (SOL) extends online convex optimization by penalizing the learner for both the hitting cost and the switching cost between consecutive decisions. While strong convexity substantially improves strongly adaptive regret and dynamic regret in standard online learning, whether similar gains remain achievable in smoothed online learning has remained open, in part due to an earlier $\Omega(\sqrt{T})$ adaptive lower-bound claim for strongly convex losses. In this paper, we resolve this question by uncovering a hitting-cost cancellation flaw in that $\Omega(\sqrt{T})$ argument and establish new strongly adaptive and dynamic lower bounds under strong convexity. To match these lower bounds, we design a meta-expert algorithm that adapts movement-penalized exponential weighting to strong convexity. Theoretical analyses show our algorithm attains $O(\log T)$ strongly adaptive regret with switching cost, while a sparse expert variant achieves logarithmic per-round space and computation at the cost of an extra logarithmic factor in regret. Adapting an unbiased random comparator sequence reduction to SOL then lifts these interval guarantees directly to $\widetilde{O}(T^{1/3}P_T^{2/3})$ dynamic regret with switching cost, where $P_T$ denotes the comparator path length.
\end{abstract}

\section{Introduction}
\label{sec:introduction}

Online learning (OL) models sequential decision-making against an unknown, potentially changing environment~\citep{zinkevich2003online,shalev2012online,hazan2016introduction}. In each round $t$, a learner chooses an \playedpoint{} $\mathbf{x}_t$ from a nonempty compact convex decision set $\X$ using only feedback from earlier rounds. The environment then reveals a convex loss function $f_t:\X\to\R$, so the learner incurs the round loss $f_t(\mathbf{x}_t)$. In many practical applications, however, changing decisions from one round to the next carries substantial physical or operational overhead. Typical examples include powering servers on or off in a data center to follow fluctuating demand~\citep{lin2013dynamic}, or adjusting control setpoints in power and industrial systems~\citep{goel2017thinking,li2018using}. To account for transition penalties, smoothed online learning (SOL) charges the learner both the round loss $f_t(\mathbf{x}_t)$ and a \movementcost{} $\kappa\norm{\mathbf{x}_t-\mathbf{x}_{t-1}}$ between consecutive decisions, where $\kappa$ is a known switching-cost coefficient~\citep{lin2013dynamic,bansal2015two,chen2018smoothed,goel2019beyond,zhang2021smoothed,zhang2022dnp,zhang2026revisiting}.

In online learning, the performance of a learner is commonly measured by \emph{regret}~\citep{cesabianchi2006prediction,shalev2012online,hazan2016introduction}, which compares the learner's cumulative loss over $T$ rounds against that of the single best fixed decision in hindsight. To capture local adaptation, \emph{adaptive regret}~\citep{hazan2007adaptive,hazan2009efficient} measures the worst-case regret against a stationary comparator $\mathbf{u}$ over any contiguous subinterval $I=[r,s]$. In particular, \emph{strongly adaptive regret}~\citep{daniely2015adaptive} tracks the worst-case interval regret explicitly for every interval length $\tau\in\{1,\ldots,T\}$, enforcing tight guarantees on both short and long horizons. Incorporating switching costs into this metric~\citep{daniely2019competitive,gradu2022adaptive,gradu2023adaptive,zhang2022dnp,jacobsen2026strongly}, the interval regret on $I=[r,s]$ against $\mathbf{u}$ is
\begin{equation}
 \regret_{[r,s]}^\kappa(\mathbf{u})
 =\sum_{t=r}^{s}\bigl[f_t(\mathbf{x}_t)-f_t(\mathbf{u})+\kappa\norm{\mathbf{x}_t-\mathbf{x}_{t-1}}\bigr],
 \label{eq:interval-regret}
\end{equation}
and the \emph{strongly adaptive regret with switching cost} is
\begin{equation}
 \SAregret^\kappa(T,\tau)
 =\max_{[r,r+\tau-1]\subseteq[1,T]}\;\max_{\mathbf{u}\in\X}\;\regret_{[r,r+\tau-1]}^\kappa(\mathbf{u}).
 \label{eq:adaptive-regret}
\end{equation}
Taking the maximum of~\eqref{eq:adaptive-regret} over all interval lengths $\tau$ recovers the standard adaptive regret. In addition, \emph{dynamic regret}~\citep{zinkevich2003online,hall2013dynamical,jadbabaie2015online,zhang2018adaptive} compares the learner against an arbitrary time-varying \comparisonsequence{} $\mathbf{u}_{1:T}=(\mathbf{u}_1,\ldots,\mathbf{u}_T)\in\X^T$, whose total variation is measured by its path length $P_T=\sum_{t=2}^{T}\norm{\mathbf{u}_t-\mathbf{u}_{t-1}}$. In SOL, this metric becomes the \emph{\dynamicregret{}}~\citep{li2018using,zhang2021smoothed,zhang2022dnp,jacobsen2026strongly,zhang2026revisiting},
\begin{equation}
 \regret_T^\kappa(\mathbf{u}_{1:T})
 =\sum_{t=1}^{T}\bigl[f_t(\mathbf{x}_t)-f_t(\mathbf{u}_t)+\kappa\norm{\mathbf{x}_t-\mathbf{x}_{t-1}}\bigr].
 \label{eq:dynamic-regret}
\end{equation}

Under these regret metrics, extensive guarantees have been established across different classes of loss functions. For general convex losses, standard OL achieves $\widetilde{\Theta}(\sqrt{\tau})$ strongly adaptive regret~\citep{daniely2015adaptive,jun2017improved,cutkosky2020parameter,zhang2025dual} and $\Theta(\sqrt{T(1+P_T)})$ dynamic regret~\citep{zhang2018adaptive,zhao2020dynamic}. Extending these rates to SOL ($\kappa\ge 0$) is also well studied: existing algorithms attain $\widetilde{O}(\sqrt{(1+\kappa)\tau})$ strongly adaptive regret~\citep{zhang2022dnp,jacobsen2026strongly} and $\widetilde{O}(\sqrt{(1+\kappa)T(1+P_T)})$ dynamic regret~\citep{zhang2021smoothed,zhang2022dnp,jacobsen2026strongly,zhang2026revisiting}. Meanwhile, in standard OL, strong convexity yields substantial improvements over these general convex rates~\citep{hazan2007logarithmic,hazan2014regret}. Specifically, $\mu$-strongly convex losses curve quadratically upward in every direction, improving standard OL guarantees to $O(\log T)$ strongly adaptive regret~\citep{hazan2009efficient,zhang2018dynamic,zhang2025dual} and $\widetilde{\Theta}(T^{1/3}P_T^{2/3})$ dynamic regret~\citep{baby2021expconcave,baby2022proper,wang2026switching}. These sharp gains in standard OL naturally raise a fundamental question: 
\emph{can strong convexity likewise yield sharper strongly adaptive and dynamic regret guarantees in the SOL setting?}

Surprisingly, despite this clear picture for standard OL, progress on exploiting strong convexity in SOL has remained incomplete. Under adaptive regret with switching cost, \citet[Theorem~A.5 and Lemma~A.9]{gradu2022adaptive} claimed an $\Omega(\sqrt{T})$ lower bound for strongly convex losses, which would force strongly adaptive regret to be $\Omega(\sqrt{T})$. This bound matches the $\sqrt{T}$ dependence of general convex losses, creating the impression that switching costs prevent strong convexity from achieving sub-$\sqrt{T}$ strongly adaptive guarantees. For dynamic regret, even without switching costs, existing analyses for strongly convex losses often rely on intricate specialized constructions~\citep{baby2021expconcave,baby2022proper} that do not readily accommodate per-round switching costs.

\paragraph{Our contributions.} In this paper, we first resolve each of these obstacles in turn. Examining the lower-bound proof of \citet{gradu2022adaptive}, we uncover a critical cancellation gap: their argument converts a lower bound on cumulative movement directly into full-horizon regret, overlooking that the cumulative hitting-cost difference against the stationary comparator can be strictly negative and cancel out the switching cost. We refute this claim via an explicit counterexample (Proposition~\ref{prop:gradu-counterexample}), then establish new strongly convex lower bounds across arbitrary interval lengths $\tau$ and path-length budgets $P$ (Theorems~\ref{thm:adaptive-lower-bound} and~\ref{thm:dynamic-lower-bound}). Next, to overcome the complexity of dynamic regret analysis, we adapt the unbiased random comparator sequence reduction of \citet{wang2026switching} to strongly convex SOL, showing that our strongly adaptive regret guarantee in SOL can lift directly to a \dynamicregret{} bound (Theorem~\ref{thm:sol-reduction}).

With these foundations in place, we design a meta-expert algorithm for strongly convex losses that strictly breaks the general convex rates despite switching costs. Specifically, we adapt movement-penalized meta aggregation~\citep{zhang2021smoothed,zhang2026revisiting} by doubling the movement penalty with a constant learning rate tuned to strong convexity. Strong convexity and this extra penalty absorb the per-round aggregation cost and switching overhead, keeping the meta regret logarithmic. Combining this aggregation with active-interval experts yields strongly adaptive regret matching Theorem~\ref{thm:adaptive-lower-bound} up to logarithmic factors, while a sparse variant based on geometric covering intervals~\citep{daniely2015adaptive} achieves logarithmic per-round memory and computation at the cost of an extra logarithmic factor in regret (Theorem~\ref{thm:adaptive-strongly-convex}). Applying our SOL reduction then immediately lifts these guarantees to optimal dynamic regret matching Theorem~\ref{thm:dynamic-lower-bound} up to logarithmic factors (Theorem~\ref{thm:strongly-convex}). Table~\ref{tab:comparison} collects our lower and upper bounds alongside existing convex results.

\begin{table}[t]
 \centering
 \caption{Comparison of strongly adaptive regret (interval length $\tau$) and dynamic regret (path length $P_T$) bounds in SOL. We display only the dominant terms for clarity. The convex lower bounds follow from applying the static lower bounds of~\citet{cesabianchi2006prediction} and~\citet[Theorem~5]{geulen2010regret} to an interval of length $\tau$, together with the standard ($\kappa=0$) dynamic regret lower bound of~\citet[Theorem~2]{zhang2018adaptive}.}
 \label{tab:comparison}
 \footnotesize
 \setlength{\tabcolsep}{3.5pt}
 \renewcommand{\arraystretch}{1.18}
 \begin{tabular}{@{} >{\raggedright\arraybackslash}p{4.3cm} >{\raggedright\arraybackslash}p{2.0cm} l l @{}}
  \toprule
  Bound / Reference & Loss class & Strongly adaptive regret ($\tau$) & Dynamic regret \\
  \midrule
  Lower~\citep{cesabianchi2006prediction,geulen2010regret,zhang2018adaptive} & Convex & $\Omega(\sqrt{(1+\kappa)\tau})$ & $\Omega(\sqrt{T(1+P_T)})$ \\
  Upper~\citep{zhang2021smoothed,zhang2022dnp,jacobsen2026strongly,zhang2026revisiting} & Convex & $\widetilde{O}(\sqrt{(1+\kappa)\tau})$ & $\widetilde{O}(\sqrt{(1+\kappa)T(1+P_T)})$ \\
  \midrule
  \textbf{Lower (Sec.~\ref{sec:lower-bounds})} & Strongly convex & $\Omega((1+\kappa)\log(1+\frac{\tau}{1+\kappa}))$ & $\Omega((1+\kappa)^{2/3}T^{1/3}P_T^{2/3})$ \\
  \textbf{Upper (Sec.~\ref{sec:algorithm-strongly-convex})} & Strongly convex & $O((1+\kappa)\log T)$ & $\widetilde{O}((1+\kappa)^{2/3}T^{1/3}P_T^{2/3})$ \\
  \bottomrule
 \end{tabular}
\end{table}

\paragraph{Organization.} The remainder of this paper is organized as follows. Section~\ref{sec:related-work} reviews related work. Section~\ref{sec:definitions} states our assumptions and notation. Section~\ref{sec:lower-bounds} refutes the earlier $\Omega(\sqrt{T})$ strongly convex adaptive lower bound and establishes our strongly convex lower bounds. Section~\ref{sec:algorithm-strongly-convex} presents our strongly adaptive algorithm, the SOL reduction, and the resulting dynamic regret guarantees. Section~\ref{sec:analysis} gives the core analyses of our lower and upper bounds, and Section~\ref{sec:conclusion} concludes the paper, with remaining proof details deferred to the appendices.

\section{Related work}
\label{sec:related-work}

We review prior work along two themes: standard online learning and smoothed online learning.

\subsection{Online learning}
\label{sec:related-curved-ol}

In standard OL, regret against a single fixed decision (also called \emph{static regret}) has been thoroughly characterized~\citep{zinkevich2003online}. For general convex losses, online gradient descent achieves the optimal $O(\sqrt{T})$ rate~\citep{zinkevich2003online}. Strong convexity yields an exponential improvement, reducing static regret to $\Theta(\log T)$~\citep{hazan2007logarithmic,hazan2014regret}.

To evaluate local performance in changing environments, strongly adaptive regret~\citep{daniely2015adaptive} measures worst-case regret over contiguous subintervals, corresponding to~\eqref{eq:adaptive-regret} with $\kappa=0$. For general convex losses, existing algorithms achieve $\widetilde{O}(\sqrt{\tau})$ strongly adaptive regret for every interval length $\tau$~\citep{daniely2015adaptive,jun2017improved}. Under strong convexity, these guarantees tighten to logarithmic dependence on the horizon. Specifically, for $\mu$-strongly convex losses, \citet{zhang2018dynamic} achieved $O(\log T)$ adaptive regret, or $O(\log\tau\log T)$ while maintaining only $O(\log T)$ active experts per round. Subsequent universal methods~\citep{zhang2025dual} further achieve $O(\log\tau\log T)$ strongly adaptive regret for strongly convex losses without knowing the curvature parameter in advance.

Dynamic regret~\citep{zinkevich2003online}, given by~\eqref{eq:dynamic-regret} with $\kappa=0$, compares the learner against an arbitrary \comparisonsequence{} $\mathbf{u}_{1:T}$ of path length $P_T$. For general convex losses, the optimal rate is $\Theta(\sqrt{T(1+P_T)})$~\citep{zhang2018adaptive}. Under strong convexity, \citet{baby2022proper} established the optimal $\widetilde{O}(T^{1/3}P_T^{2/3})$ dynamic regret rate through a specialized multi-stage construction that is difficult to adapt once switching costs are present. Taking a more modular route, \citet{wang2026switching} reduced dynamic regret to \emph{switching regret} (regret against piecewise-constant comparator sequences with a bounded number of shifts) via unbiased random comparator sequences. This reduction achieves $\widetilde{O}(T^{1/3}P_T^{2/3})$ under strong convexity without dimension dependence, making it a natural bridge to strongly convex SOL in Section~\ref{sec:algorithm-strongly-convex}.

\subsection{Smoothed online learning}
\label{sec:related-smoothed}

Smoothed online learning arises in sequential applications where changing decisions incurs real physical or operational overhead~\citep{lin2013dynamic}. Beyond regret, a substantial body of work evaluates SOL through the \emph{competitive ratio}, defined as the worst-case ratio between the learner's total cost and that of an offline optimum~\citep{lin2013dynamic,chen2018smoothed,zhang2026revisiting}. Most competitive-ratio algorithms, however, rely on a lookahead model in which the learner observes the round loss $f_t$ before selecting $\mathbf{x}_t$, whereas we study the standard online model where $\mathbf{x}_t$ must be chosen prior to seeing $f_t$.

Under regret metrics without lookahead, prior algorithmic work in SOL has focused on general convex losses. \citet{zhang2021smoothed,zhang2026revisiting} proposed SAder, which adds expert movement to its meta weight updates to achieve $O(\sqrt{T(1+P_T)})$ dynamic regret for constant switching coefficient $\kappa$. Using an online bit-prediction meta strategy (Discounted-Normal-Predictor), \citet{zhang2022dnp} achieved $O(\sqrt{(1+\kappa)\tau\log T})$ strongly adaptive regret and $O(\sqrt{(1+\kappa)T(1+P_T)\log T})$ dynamic regret simultaneously. \citet{jacobsen2026strongly} further extended strongly adaptive guarantees in SOL to time-varying switching coefficients. Although SAder already penalizes expert movement during meta aggregation, it operates on general convex losses with decaying step sizes and stops at square-root rates. None of these general convex methods exploits strong convexity to move beyond the $\sqrt{\tau}$ and $\sqrt{T(1+P_T)}$ rates. By contrast, Section~\ref{sec:algorithm-strongly-convex} pairs movement-penalized aggregation with strong convexity to use a fixed curvature-dependent learning rate, reducing strongly adaptive regret to logarithmic scaling.

On the lower-bound side, \citet[Theorem~A.5 and Lemma~A.9]{gradu2022adaptive} argued for an $\Omega(\sqrt{T})$ adaptive regret lower bound under strong convexity with switching costs by lower-bounding cumulative movement over alternating quadratic losses. Section~\ref{sec:refuting-gradu} exposes a hitting-cost cancellation gap in the final step of that argument and provides an explicit counterexample, before Section~\ref{sec:sc-lower-bounds} establishes the true strongly adaptive and dynamic lower bounds under strong convexity.

\section{Preliminaries}
\label{sec:definitions}

Throughout the paper, $\norm{\cdot}$ and $\inner{\cdot,\cdot}$ denote the Euclidean norm and inner product on $\R^d$, $B(\mathbf{c},r)=\{\mathbf{z}\in\R^d:\norm{\mathbf{z}-\mathbf{c}}\le r\}$ denotes the closed Euclidean ball, $\Pi_{\mathcal{K}}$ denotes the Euclidean projection onto a nonempty closed convex set $\mathcal{K}$, and $H_n=\sum_{k=1}^{n}1/k$ ($H_0=0$) denotes the $n$th harmonic number. Every loss function $f_t$ is convex on the decision set $\X\subseteq\R^d$.

\begin{assumption}
 \label{ass:diameter}
 The decision set $\X\subseteq\R^d$ is nonempty, closed, and convex, with diameter at most $D>0$,
 \begin{equation}
  \norm{\mathbf{x}-\mathbf{y}}\le D,
  \qquad \forall\,\mathbf{x},\mathbf{y}\in\X.
  \label{eq:diameter}
 \end{equation}
\end{assumption}

\begin{assumption}
 \label{ass:subgradients}
 Each loss function $f_t$ admits a subgradient at every point of $\X$ with uniformly bounded norm,
 \begin{equation}
  \norm{\mathbf{g}}\le G,
  \qquad \forall\,\mathbf{x}\in\X,\ \mathbf{g}\in\partial f_t(\mathbf{x}),\ t\in\{1,\ldots,T\}.
  \label{eq:subgradient-bound}
 \end{equation}
\end{assumption}

\begin{definition}
 \label{def:strong-convexity}
 Given $\mu>0$, a function $f:\X\to\R$ is $\mu$-strongly convex if, for all $\mathbf{x},\mathbf{y}\in\X$ and all $\mathbf{g}\in\partial f(\mathbf{x})$,
 \begin{equation}
  f(\mathbf{y})\ge f(\mathbf{x})+\inner{\mathbf{g},\mathbf{y}-\mathbf{x}}+\frac{\mu}{2}\norm{\mathbf{y}-\mathbf{x}}^2.
  \label{eq:strong-convexity}
 \end{equation}
\end{definition}

In all upper bounds, constants hidden in $O(\cdot)$ and $\widetilde{O}(\cdot)$ depend only on $D,G,\mu$, while $\kappa\ge 0$, $T\ge 2$, $\tau$, and $P_T$ are kept explicit.

\section{Lower bounds for strongly convex losses}
\label{sec:lower-bounds}

Before presenting our algorithm, we resolve the lower-bound landscape for strongly convex SOL. We first refute the existing $\Omega(\sqrt{T})$ strongly convex adaptive lower-bound claim via an explicit counterexample, and then establish the strongly adaptive and dynamic lower bounds under strong convexity.

\subsection{Refuting the earlier strongly convex adaptive lower bound}
\label{sec:refuting-gradu}

\citet[Theorem~A.5 and Lemma~A.9]{gradu2022adaptive} argued that any online learner on $\X=[-1,1]$ incurs $\Omega(\sqrt{T})$ adaptive regret with switching costs even when the losses are strongly convex. Denote by $R$ the learner's worst-case switching-free adaptive regret ($\kappa=0$). Their construction partitions $[1,T]$ into $M=\lfloor T/L\rfloor$ contiguous blocks of length $L=\lceil 4R\rceil$ with quadratic losses $f_t(x)=(x-\sigma_t)^2$, where $\sigma_t$ alternates between $+1$ and $-1$ across blocks. Within each single block, the local optimal comparator $u=\sigma_t$ incurs zero loss, so achieving switching-free regret at most $R$ on every block forces the learner to choose decision points within distance $1/2$ of $\sigma_t$ at least once per block. Consequently, the learner must switch across consecutive blocks and incur cumulative movement $\sum_{t=1}^{T}|x_t-x_{t-1}|=\Omega(T/R)$. Theorem~A.5 of~\citet{gradu2022adaptive} then treats this cumulative movement $\Omega(T/R)$ directly as a lower bound on the full-horizon regret with switching cost $\regret_{[1,T]}^\kappa(u^*)$, where $u^*\in\argmin_{u\in[-1,1]}\sum_{t=1}^{T}f_t(u)$ is the best global stationary comparator, balancing $R$ against $\Omega(T/R)$ to claim $\Omega(\sqrt{T})$.

This last step contains a fundamental cancellation gap. Within any single block $B$, the local optimal comparator $u_B^*=\sigma_t$ incurs zero loss, so the block hitting cost $\sum_{t\in B}[f_t(x_t)-f_t(u_B^*)]=\sum_{t\in B}f_t(x_t)$ is always nonnegative. When extending directly to the full horizon $[1,T]$, however, the cumulative hitting cost relative to the best \emph{global} stationary comparator $u^*$ is no longer guaranteed to be nonnegative. Specifically, the full-horizon regret with switching cost decomposes as
\begin{equation}
 \regret_{[1,T]}^\kappa(u^*)
 =\underbrace{\sum_{t=1}^{T}\bigl[f_t(x_t)-f_t(u^*)\bigr]}_{\text{global hitting cost}}
 +\kappa\sum_{t=1}^{T}|x_t-x_{t-1}|.
 \label{eq:gradu-decomposition}
\end{equation}
Because $\sigma_t$ alternates equally between $+1$ and $-1$ across blocks, no single fixed point achieves zero loss over $[1,T]$. The global optimum is $u^*=0$, which suffers $f_t(0)=1$ in every round for a total comparator loss of $\sum_{t=1}^{T}f_t(0)=T$. A learner that tracks $\sigma_t$ therefore incurs hitting cost only near block switches, making the global hitting cost $\sum_{t=1}^{T}[f_t(x_t)-f_t(0)]$ strictly negative of order $-\Omega(T)$. This negative term may completely cancel the $O(T/L)$ switching cost. Moreover, rescaling the losses to $f_t(x)=a(x-\sigma_t)^2$ cannot prevent this cancellation, because smaller $a$ requires proportionally longer blocks satisfying $aL\ge 4R$ to maintain $\Omega(T/R)$ movement. Proposition~\ref{prop:gradu-counterexample} formalizes this counterexample, and its proof appears in Appendix~\ref{app:gradu-lower-bound}.

\begin{proposition}
 \label{prop:gradu-counterexample}
 Let $\X=[-1,1]$, fix constants $a,\kappa>0$, an even integer $M\ge 2$, and an integer $L\ge 2$. Set $T=ML$ and partition $[1,T]$ into $M$ contiguous blocks of length $L$ with $f_t(x)=a(x-\sigma_t)^2$, where $\sigma_t$ alternates between $+1$ and $-1$ across blocks, so that every $f_t$ is $2a$-strongly convex with $|f_t'(x)|\le 4a$ on $\X$. The online learner defined by $x_0=x_1=1$ and $x_t=\sigma_{t-1}$ for $t\ge 2$ satisfies
 \begin{equation}
  \begin{aligned}
   \sum_{t=1}^{T}|x_t-x_{t-1}|&=2(M-1),
   \qquad
   \sum_{t=1}^{T}\bigl[f_t(x_t)-f_t(0)\bigr]=4a(M-1)-aT,\\
   \regret_{[1,T]}^\kappa(0)&=(4a+2\kappa)(M-1)-aT.
  \end{aligned}
  \label{eq:gradu-cancellation}
 \end{equation}
 In particular, whenever $aL\ge 4a+2\kappa$, which holds under the block-length requirement $aL\ge 4R$ of~\citet[Lemma~A.9]{gradu2022adaptive} for any switching-free adaptive regret bound $R\ge a+\kappa/2$, the full-horizon regret satisfies $\regret_{[1,T]}^\kappa(0)\le -(4a+2\kappa)<0$.
\end{proposition}

\subsection{Lower bounds for strongly convex SOL}
\label{sec:sc-lower-bounds}

With the $\Omega(\sqrt{T})$ barrier removed, we characterize the new strongly adaptive and dynamic lower bounds under strong convexity. Building on the quadratic loss construction of \citet[Section~5]{hazan2014regret}, we draw an unknown probability $\rho$ uniformly from $[0,1]$ and set $f_t(x)=\frac{1}{2}(x-Y_t)^2$ with random labels $Y_t\in\{-1,+1\}$ that equal $+1$ with probability $\rho$ and $-1$ with probability $1-\rho$. To incorporate switching costs, we divide the interval into blocks of length $h=\min\{\tau,1+\lfloor\kappa/2\rfloor\}$, draw only one fresh label at the start of each block, and repeat that same loss across all $h$ rounds of the block. Within each block, the switching cost paid to react to the revealed label completely offsets any decrease in hitting cost, which yields the strongly adaptive lower bound below (proved in Section~\ref{sec:analysis-lower} and Appendix~\ref{app:adaptive-lower-bound}).

\begin{theorem}
 \label{thm:adaptive-lower-bound}
 Let $\X=[-1,1]$, $T\ge 2$, and $\kappa\ge 0$. For every interval length $\tau\in\{1,\ldots,T\}$, every initial point $x_0\in\X$, and every randomized online algorithm, there exist $1$-strongly convex loss functions $f_{1:T}$ with $|f_t'(x)|\le 2$ on $\X$, fixed before play, such that
 \begin{equation}
  \E\bigl[\SAregret^\kappa(T,\tau)\bigr]
  \ge\frac{1}{36}(1+\kappa)\log\!\left(1+\frac{\tau}{1+\kappa}\right).
  \label{eq:sc-adaptive-lower}
 \end{equation}
\end{theorem}

\begin{figure}[t]
 \centering
 \begin{tikzpicture}[x=.83cm,y=.67cm,font=\small]
 \node[anchor=east] at (-.15,2.5) {Group $k$};
 \node[anchor=east] at (-.15,1.5) {Block $j$};
 \node[anchor=east] at (-.15,.5) {Label};
 \node[anchor=east] at (-.15,-.42) {Round $t$};
 \filldraw[fill=black!10] (0,2) rectangle (6,3);
 \filldraw[fill=black!4] (6,2) rectangle (10,3);
 \node at (3,2.5) {$k=1,\quad u_t=\theta_1$};
 \node at (8,2.5) {$k=2,\quad u_t=\theta_2$};
 \foreach \j in {1,...,5}{
   \draw ({2*\j-2},1) rectangle ({2*\j},2);
   \node at ({2*\j-1},1.5) {$\j$};
 }
 \foreach \t in {1,...,11}{
   \draw (\t-1,0) rectangle (\t,1);
   \node at (\t-.5,-.42) {$\t$};
 }
 \foreach \s in {1,3,5,7,9}{
   \node at (\s-.5,.5) {$Y_{\s}$};
   \node at (\s+.5,.5) {$Y_{\s}$};
 }
 \draw[dashed] (10,1) rectangle (11,3);
 \node at (10.5,2) {Tail};
 \node at (10.5,.5) {$\theta_2$};
\end{tikzpicture}
 \caption{Example of our lower-bound construction with $T=11$ rounds, block length $h=2$, $m=5$ complete blocks, and $M=2$ groups. Group $k=1$ contains blocks $j=1,2,3$ sharing comparator $\theta_1$ across rounds $1$ through $6$, and loss functions in the same block choose the same label.}
 \label{fig:lower-bound-blocks}
\end{figure}
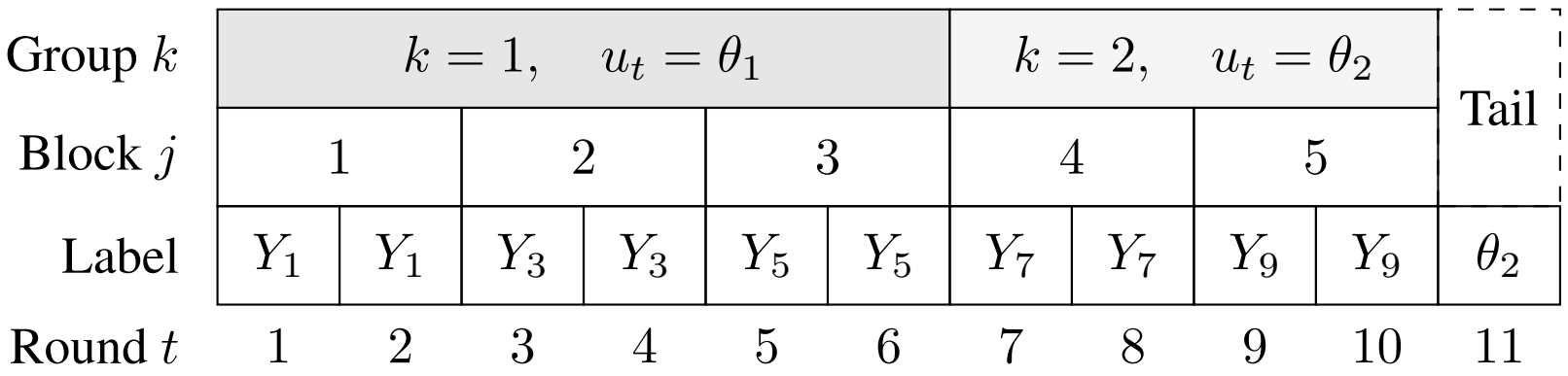

With block length $h=\min\{T,1+\lfloor\kappa/2\rfloor\}$, we partition the $m=\lfloor T/h\rfloor$ blocks into $M$ contiguous groups (Figure~\ref{fig:lower-bound-blocks}) and assign each group an independent symmetric comparator $\theta_k\in\{-\delta,+\delta\}$ drawn uniformly at random, where $M$ and $\delta$ are tuned to the path-length budget $P$. This construction yields a matching lower bound for \dynamicregret{} (proved in Section~\ref{sec:analysis-lower} and Appendix~\ref{app:dynamic-lower-bound}).

\begin{theorem}
 \label{thm:dynamic-lower-bound}
 Let $\X=[-1,1]$, $T\ge 2$, $\kappa\ge 0$, and $0\le P\le 2(T-1)$. For every initial point $x_0\in\X$ and every randomized online algorithm, there exist $1$-strongly convex loss functions with $|f_t'(x)|\le 2$ and a \comparisonsequence{} $\mathbf{u}_{1:T}\in\X^T$ with $P_T\le P$, both fixed before play, such that
 \begin{equation}
  \E\bigl[\regret_T^\kappa(\mathbf{u}_{1:T})\bigr]
  \ge\frac{1}{4096}\left[(1+\kappa)\log\!\left(1+\frac{T}{1+\kappa}\right)
  +\min\Bigl\{T,\,(1+\kappa)^{2/3}T^{1/3}P^{2/3}\Bigr\}\right].
  \label{eq:sc-dynamic-lower}
 \end{equation}
\end{theorem}

\section{Algorithm and upper bounds for strongly convex losses}
\label{sec:algorithm-strongly-convex}

We now present an algorithm for strongly convex SOL. Following the two-stage reduction outlined in Section~\ref{sec:introduction}, we first establish strongly adaptive regret with switching cost and then transition to \dynamicregret{}.

\subsection{Strongly adaptive regret with switching cost}
\label{sec:strongly-convex-adaptive}

Our algorithm follows the two-level meta-expert framework~\citep{daniely2015adaptive,zhang2018dynamic}, maintaining $N$ experts indexed by active intervals $[r_i,s_i]\subseteq[1,T]$. At each round $t$, expert $i$ proposes an \expertpoint{} $\mathbf{x}_{t,i}$, and the \master{} submits their convex combination $\mathbf{x}_t=\sum_{i=1}^{N}p_{t,i}\mathbf{x}_{t,i}$ using weights $\{p_{t,i}\}_{i=1}^{N}$.

After observing a subgradient $\mathbf{g}_t\in\partial f_t(\mathbf{x}_t)$ at $\mathbf{x}_t$, the \master{} builds a shared $\mu$-strongly convex \surrogate{} via Definition~\ref{def:strong-convexity}:
\begin{equation}
 q_t(\mathbf{x})
 =\inner{\mathbf{g}_t,\mathbf{x}-\mathbf{x}_t}+\frac{\mu}{2}\norm{\mathbf{x}-\mathbf{x}_t}^2,
 \qquad \mathbf{x}\in\X.
 \label{eq:sc-surrogate}
\end{equation}
Because $f_t(\mathbf{x}_t)-f_t(\mathbf{u})\le q_t(\mathbf{x}_t)-q_t(\mathbf{u})$ for every $\mathbf{u}\in\X$, regret splits cleanly into meta regret $q_t(\mathbf{x}_t)-q_t(\mathbf{x}_{t,i})$ and expert regret $q_t(\mathbf{x}_{t,i})-q_t(\mathbf{u})$. Moreover, sharing $q_t$ gives every expert the gradient $\nabla q_t(\mathbf{x}_{t,i})=\mathbf{g}_t+\mu(\mathbf{x}_{t,i}-\mathbf{x}_t)$, whose norm is at most $G_q:=G+\mu D$.

\begin{algorithm2e}[t]
 \caption{Meta algorithm for strongly convex losses}
 \label{alg:sc-meta}
 \LinesNumbered
 \DontPrintSemicolon
 \KwIn{Decision set $\X$, initial point $\mathbf{x}_0\in\X$, horizon $T\ge 2$, parameters $D,G,\mu,\kappa$, and active intervals $\{[r_i,s_i]\}_{i=1}^{N}$}
 Set $\eta$ by~\eqref{eq:sc-meta-rate}, and initialize $p_{1,i}=1/N$ and $\mathbf{x}_{0,i}=\mathbf{x}_0$ for all $i\in\{1,\ldots,N\}$.\;
 \For{$t=1,\ldots,T$}{
  Receive expert points $\mathbf{x}_{t,i}\in\X$ from Algorithm~\ref{alg:sc-expert} and submit $\mathbf{x}_t=\sum_{i=1}^{N}p_{t,i}\mathbf{x}_{t,i}$.\;
  Observe $\mathbf{g}_t\in\partial f_t(\mathbf{x}_t)$ and construct $q_t$ by~\eqref{eq:sc-surrogate}.\;
  Compute $m_{t,i}$ and $\ell_{t,i}$ by~\eqref{eq:meta-update-cost}, and update $\hat{p}_{t,i}$ and $p_{t+1,i}$ by~\eqref{eq:fixed-share-weights}.\;
  Pass $\mathbf{g}_t$ and $\mathbf{x}_t$ to active experts $i$ to compute $\mathbf{x}_{t+1,i}$.\;
 }
\end{algorithm2e}

\paragraph{Meta algorithm.} To break the $O(\sqrt{T})$ barrier of general convex SOL aggregation, the \master{} adjusts the movement penalty in movement-penalized exponential weighting~\citep{zhang2021smoothed,zhang2026revisiting} to $2\kappa$ and uses a constant learning rate $\eta=\Theta(1/(1+\kappa))$. For each expert $i$, define its single-step movement $m_{t,i}$, the weighted average movement $\bar{m}_t$, and the meta update cost $\ell_{t,i}$ by
\begin{equation}
 m_{t,i}=\norm{\mathbf{x}_{t,i}-\mathbf{x}_{t-1,i}},
 \qquad
 \bar{m}_t=\sum_{i=1}^{N}p_{t,i}m_{t,i},
 \qquad
 \ell_{t,i}=q_t(\mathbf{x}_{t,i})+2\kappa m_{t,i}.
 \label{eq:meta-update-cost}
\end{equation}
Starting from $p_{1,i}=1/N$, the \master{} computes $Z_t=\sum_{i=1}^{N}p_{t,i}\exp(-\eta\ell_{t,i})$ and applies exponential weighting followed by standard fixed-share mixing~\citep{herbster1998tracking}:
\begin{equation}
 \hat{p}_{t,i}=\frac{p_{t,i}\exp(-\eta\ell_{t,i})}{Z_t},
 \qquad
 p_{t+1,i}=\left(1-\frac{1}{T}\right)\hat{p}_{t,i}+\frac{1}{TN}.
 \label{eq:fixed-share-weights}
\end{equation}
Here fixed-share mixing keeps every weight at least $1/(TN)$ so that any expert can be tracked from an arbitrary starting round, while shifting the output by at most $D/T$ per round. Let $B_t=\norm{\sum_{i=1}^{N}(\hat{p}_{t,i}-p_{t,i})\mathbf{x}_{t,i}}$ for $t\ge 1$ denote the movement caused by the exponential weight update, and set the constant learning rate
\begin{equation}
 \eta=\min\left\{
  \frac{1}{D(G_q+2\kappa)},\;
  \frac{\mu}{4eG_q(G_q+\kappa)},\;
  \frac{1}{12e\kappa D}
 \right\},
 \label{eq:sc-meta-rate}
\end{equation}
where $e=\exp(1)$ and the third term is omitted when $\kappa=0$. Existing movement-penalized meta analyses~\citep{zhang2021smoothed,zhang2026revisiting} bound $B_t$ via $\ell_1$ weight variation, leaving an $O(\eta)$ per-round residual that forces $\eta=\Theta(1/\sqrt{T})$. By contrast, our pairwise decomposition splits $B_t$ into a weighted squared-distance term $\sum_{i=1}^{N}p_{t,i}\norm{\mathbf{x}_{t,i}-\mathbf{x}_t}^2$ and a linear average-movement term $\bar{m}_t$. Under~\eqref{eq:sc-meta-rate}, strong convexity absorbs both loss variance and the squared part of $\kappa B_t$, while the extra $\kappa\bar{m}_t$ surplus from the $2\kappa$ penalty absorbs both movement variance and part of $\kappa B_t$. Eliminating this per-round residual keeps $\eta=\Theta(1/(1+\kappa))$ independent of $T$, reducing meta regret to $O((1+\kappa)\log T)$. More details appear in Section~\ref{sec:analysis-upper}.

\paragraph{Expert.} Dynamically adding or retiring sleeping experts~\citep{daniely2015adaptive,zhang2018dynamic} renormalizes active weights and creates abrupt switching costs. Instead, we keep all $N$ experts permanently in the expert pool. Outside its active interval $[r_i,s_i]$, expert $i$ outputs the fixed anchor $\mathbf{x}_0$ with zero movement. Inside the interval, it runs projected OGD~\citep{hazan2007logarithmic} on $q_t$ with local step size $1/(\mu(t-r_i+1))$, giving both $O(\log T)$ regret and $O(\log T)$ cumulative movement.

We instantiate $\{[r_i,s_i]\}_{i=1}^{N}$ either as the \emph{\densefamily{}} with $r_i\in\{1,\ldots,T\}$, $s_i=T$, and $N=T$, or as the \emph{\sparsefamily{}} using the geometric covering intervals~\citep{daniely2015adaptive}
\begin{equation}
 \mathcal{I}=\bigcup_{k=0}^{\lfloor\log_2 T\rfloor}
 \bigl\{[j\cdot 2^k,\,(j+1)\cdot 2^k-1]\cap[1,T]: j\ge 1,\ j\cdot 2^k\le T\bigr\},
 \label{eq:gc-intervals}
\end{equation}
which has $N<2T$ experts and leaves at most $O(\log T)$ active or retiring experts per round. Because all remaining inactive experts output $\mathbf{x}_0$ with zero movement, they collapse into two aggregate groups whose update is algebraically identical to~\eqref{eq:fixed-share-weights}, cutting per-round space and computation to $O(\log T)$ (Appendix~\ref{app:sparse-implementation}). Algorithms~\ref{alg:sc-meta} and~\ref{alg:sc-expert} summarize the procedure.

\begin{algorithm2e}[t]
 \caption{Expert algorithm for strongly convex losses on active interval $[r_i,s_i]$}
 \label{alg:sc-expert}
 \LinesNumbered
 \DontPrintSemicolon
 \KwIn{Decision set $\X$, initial point $\mathbf{x}_0\in\X$, strong convexity parameter $\mu$, and active interval $[r_i,s_i]$}
 Set $\mathbf{x}_{0,i}=\mathbf{x}_{1,i}=\mathbf{x}_0$.\;
 \For{$t=1,\ldots,T$}{
  \eIf{$r_i\le t<s_i$}{
   Output $\mathbf{x}_{t,i}$.\;
   Receive $\mathbf{g}_t$ and $\mathbf{x}_t$, and compute $\nabla q_t(\mathbf{x}_{t,i})=\mathbf{g}_t+\mu(\mathbf{x}_{t,i}-\mathbf{x}_t)$.\;
   Set $k=t-r_i+1$ and $\mathbf{x}_{t+1,i}=\Pi_{\X}\bigl(\mathbf{x}_{t,i}-\frac{1}{\mu k}\nabla q_t(\mathbf{x}_{t,i})\bigr)$.\;
  }{
   Output $\mathbf{x}_{t,i}$.\;
   Set $\mathbf{x}_{t+1,i}=\mathbf{x}_0$.\;
  }
 }
\end{algorithm2e}

\begin{theorem}
 \label{thm:adaptive-strongly-convex}
 Suppose Assumptions~\ref{ass:diameter} and~\ref{ass:subgradients} hold under Definition~\ref{def:strong-convexity}. There exists a constant $C>0$ depending only on $D,G,\mu$ such that for every $\kappa\ge 0$ and every interval length $\tau\in\{1,\ldots,T\}$, the outputs of Algorithms~\ref{alg:sc-meta} and~\ref{alg:sc-expert} satisfy
 \begin{equation}
  \SAregret^\kappa(T,\tau)
  \le\begin{cases}
   C(1+\kappa)\min\bigl\{\tau,\;\log T\bigr\} & \text{for the \densefamily{}},\\[4pt]
   C(1+\kappa)\min\bigl\{\tau,\;(1+\log\tau)\log T\bigr\} & \text{for the \sparsefamily{}}.
  \end{cases}
  \label{eq:sc-adaptive-bound}
 \end{equation}
\end{theorem}

The proof of Theorem~\ref{thm:adaptive-strongly-convex} is presented in Section~\ref{sec:analysis-upper}.

\begin{remark}
 Compared with Theorem~\ref{thm:adaptive-lower-bound}, the \densefamily{} achieves the optimal dependence on $\kappa$ and $\tau$ up to a $\log T/\log(1+\tau/(1+\kappa))$ factor, matching it whenever $\tau=\Theta(T)$. Meanwhile, the \sparsefamily{} reduces per-round space and computation to $O(\log T)$ at the cost of an extra $1+\log\tau$ factor.
\end{remark}

\subsection{From strongly adaptive regret to dynamic regret}
\label{sec:strongly-convex-dynamic}

Theorem~\ref{thm:adaptive-strongly-convex} bounds interval regret against stationary comparators. To handle a time-varying \comparisonsequence{} $\mathbf{u}_{1:T}\in\X^T$, one approach is to approximate $\mathbf{u}_{1:T}$ by a piecewise-constant sequence within distance $\epsilon$ and apply the interval bound on each constant segment. However, any deterministic approximation incurs an $O(G\epsilon)$ first-order error per round, which cannot reach the $T^{1/3}P_T^{2/3}$ rate. Following \citet[Lemma~1]{wang2026switching}, we introduce a random piecewise-constant \auxiliarysequence{} $\mathbf{V}_{1:T}$ with $\E[\mathbf{V}_t]=\mathbf{u}_t$ purely for the analysis. On smooth quadratic losses, unbiasedness cancels the first-order error in expectation and leaves only an $O(\epsilon^2)$ second-order term, though $\mathbf{V}_t$ may step outside $\X$ while staying inside the enlarged Euclidean ball $B(\mathbf{x}_0,2D)$ of radius $2D$ centered at $\mathbf{x}_0$.

To compete against comparators in $B(\mathbf{x}_0,2D)$ while keeping played decisions feasible, we run Algorithms~\ref{alg:sc-meta} and~\ref{alg:sc-expert} on $B(\mathbf{x}_0,2D)$ initialized at $\mathbf{y}_0=\mathbf{x}_0$, obtain iterates $\mathbf{y}_t\in B(\mathbf{x}_0,2D)$, and submit $\mathbf{x}_t=\Pi_{\X}(\mathbf{y}_t)$. Because feedback $\mathbf{g}_t\in\partial f_t(\mathbf{x}_t)$ is observed only at $\mathbf{x}_t$ and $f_t$ need not be smooth or defined outside $\X$, we extend each loss to a smooth $\mu$-strongly convex quadratic on $B(\mathbf{x}_0,2D)$ via the corrected gradient and surrogate of \citet{wang2026switching}:
\begin{equation}
 \mathbf{n}_t=\frac{\mathbf{y}_t-\mathbf{x}_t}{\norm{\mathbf{y}_t-\mathbf{x}_t}}\quad(\mathbf{y}_t\ne\mathbf{x}_t),
 \qquad
 \mathbf{b}_t=\begin{cases}
  \mathbf{g}_t, & \mathbf{y}_t=\mathbf{x}_t \text{ or } \inner{\mathbf{g}_t,\mathbf{n}_t}\ge 0,\\[4pt]
  \mathbf{g}_t-\inner{\mathbf{g}_t,\mathbf{n}_t}\mathbf{n}_t, & \mathbf{y}_t\ne\mathbf{x}_t \text{ and } \inner{\mathbf{g}_t,\mathbf{n}_t}<0,
 \end{cases}
 \label{eq:corrected-gradient}
\end{equation}
\begin{equation}
 Q_t(\mathbf{z})
 =\inner{\mathbf{b}_t,\mathbf{z}-\mathbf{y}_t}+\frac{\mu}{2}\norm{\mathbf{z}-\mathbf{x}_t}^2,
 \qquad \mathbf{z}\in B(\mathbf{x}_0,2D).
 \label{eq:ball-surrogate}
\end{equation}
By projection optimality, dropping any negative component along the outward normal $\mathbf{n}_t$ ensures $\inner{\mathbf{b}_t,\mathbf{y}_t-\mathbf{x}_t}\ge 0$ and $\inner{\mathbf{b}_t,\mathbf{x}_t-\mathbf{u}}\ge\inner{\mathbf{g}_t,\mathbf{x}_t-\mathbf{u}}$ for all $\mathbf{u}\in\X$, so strong convexity of $f_t$ yields $f_t(\mathbf{x}_t)-f_t(\mathbf{u})\le Q_t(\mathbf{y}_t)-Q_t(\mathbf{u})$. On $B(\mathbf{x}_0,2D)$, $Q_t$ is $\mu$-strongly convex with $\nabla^2 Q_t=\mu\mathbf{I}_d$ and gradient norm at most $G+3\mu D$. Theorem~\ref{thm:adaptive-strongly-convex} therefore applies directly to $Q_t$ on $B(\mathbf{x}_0,2D)$ with one projection $\mathbf{x}_t=\Pi_{\X}(\mathbf{y}_t)$ per round, because all its assumptions and derivation remain satisfied. Theorem~\ref{thm:sol-reduction} turns this interval bound into a \dynamicregret{} guarantee by adapting the reduction of \citet{wang2026switching} to SOL.

\begin{theorem}
 \label{thm:sol-reduction}
 Suppose Assumptions~\ref{ass:diameter} and~\ref{ass:subgradients} hold under Definition~\ref{def:strong-convexity}, and let $\kappa\ge 0$. Consider an online learner running on $B(\mathbf{x}_0,2D)$ against the surrogates~\eqref{eq:ball-surrogate}, initialized at $\mathbf{y}_0=\mathbf{x}_0$, that outputs $\mathbf{y}_t\in B(\mathbf{x}_0,2D)$ and plays $\mathbf{x}_t=\Pi_{\X}(\mathbf{y}_t)$ at each round $t\in\{1,\ldots,T\}$. Assume there exists $A_T\ge 0$ such that for every subinterval $[r,s]\subseteq[1,T]$ and every stationary point $\mathbf{v}\in B(\mathbf{x}_0,2D)$,
 \begin{equation}
  \sum_{t=r}^{s}\bigl[Q_t(\mathbf{y}_t)-Q_t(\mathbf{v})+\kappa\norm{\mathbf{y}_t-\mathbf{y}_{t-1}}\bigr]\le A_T.
  \label{eq:ball-interval-assumption}
 \end{equation}
 Then for every \comparisonsequence{} $\mathbf{u}_{1:T}\in\X^T$ and every switching threshold $\epsilon\in(0,D]$,
 \begin{equation}
  \regret_T^\kappa(\mathbf{u}_{1:T})
  \le A_T\left(1+\frac{P_T}{\epsilon}\right)+\frac{\mu}{2}T\epsilon^2.
  \label{eq:sol-reduction}
 \end{equation}
\end{theorem}

\begin{proof}
Because $\mathbf{y}_0=\mathbf{x}_0\in\X$, we have $\mathbf{x}_t=\Pi_{\X}(\mathbf{y}_t)$ for every $t\in\{0,1,\ldots,T\}$. Nonexpansiveness of the Euclidean projection $\Pi_{\X}$ gives $\norm{\mathbf{x}_t-\mathbf{x}_{t-1}}\le\norm{\mathbf{y}_t-\mathbf{y}_{t-1}}$ for every $t\in\{1,\ldots,T\}$. Combining this with $f_t(\mathbf{x}_t)-f_t(\mathbf{u}_t)\le Q_t(\mathbf{y}_t)-Q_t(\mathbf{u}_t)$ and summing over $t=1,\ldots,T$ yields
\[
 \regret_T^\kappa(\mathbf{u}_{1:T})
 \le\sum_{t=1}^{T}\bigl[Q_t(\mathbf{y}_t)-Q_t(\mathbf{u}_t)+\kappa\norm{\mathbf{y}_t-\mathbf{y}_{t-1}}\bigr].
\]
For any threshold $\epsilon\in(0,D]$, let $\mathbf{V}_{1:T}\in B(\mathbf{x}_0,2D)^T$ be the random piecewise-constant \auxiliarysequence{} of \citet[Lemma~1]{wang2026switching}, constructed solely for the analysis so that $\E[\mathbf{V}_t]=\mathbf{u}_t$, $\E[\norm{\mathbf{V}_t-\mathbf{u}_t}^2]\le\epsilon^2$, and $\E[J(\mathbf{V}_{1:T})]\le P_T/\epsilon$, where $J(\mathbf{V}_{1:T})=\sum_{t=2}^{T}\mathbf{1}_{\{\mathbf{V}_t\ne\mathbf{V}_{t-1}\}}$ counts its switches. Adding and subtracting $Q_t(\mathbf{V}_t)$ in each round and taking expectations over $\mathbf{V}_{1:T}$ gives
\[
 \regret_T^\kappa(\mathbf{u}_{1:T})
 \le\E\!\left[\sum_{t=1}^{T}\bigl(Q_t(\mathbf{y}_t)-Q_t(\mathbf{V}_t)+\kappa\norm{\mathbf{y}_t-\mathbf{y}_{t-1}}\bigr)\right]
 +\E\!\left[\sum_{t=1}^{T}\bigl(Q_t(\mathbf{V}_t)-Q_t(\mathbf{u}_t)\bigr)\right].
\]
Every realization of $\mathbf{V}_{1:T}$ partitions $[1,T]$ into $1+J(\mathbf{V}_{1:T})$ disjoint constant segments. Because switching costs sum directly across disjoint segments, applying~\eqref{eq:ball-interval-assumption} on each segment bounds the first expectation by $A_T(1+\E[J(\mathbf{V}_{1:T})])\le A_T(1+P_T/\epsilon)$. For the second expectation, since $\nabla^2 Q_t=\mu\mathbf{I}_d$ and $\E[\mathbf{V}_t]=\mathbf{u}_t$, an exact second-order Taylor expansion around $\mathbf{u}_t$ shows
\[
 \E\bigl[Q_t(\mathbf{V}_t)-Q_t(\mathbf{u}_t)\bigr]
 =\inner{\nabla Q_t(\mathbf{u}_t),\E[\mathbf{V}_t-\mathbf{u}_t]}+\frac{\mu}{2}\E\bigl[\norm{\mathbf{V}_t-\mathbf{u}_t}^2\bigr]
 \le\frac{\mu}{2}\epsilon^2.
\]
Summing over $t=1,\ldots,T$ establishes~\eqref{eq:sol-reduction}.
\end{proof}

Applying Theorem~\ref{thm:adaptive-strongly-convex} on $B(\mathbf{x}_0,2D)$ supplies~\eqref{eq:ball-interval-assumption} with $A_T=C_1(1+\kappa)\log T$ under the \densefamily{} and $A_T=C_1(1+\kappa)\log^2 T$ under the \sparsefamily{}. Optimizing the threshold $\epsilon\in(0,D]$ in~\eqref{eq:sol-reduction} yields Theorem~\ref{thm:strongly-convex}, with the boundary case analysis deferred to Appendix~\ref{app:sc-dynamic-proof}.

\begin{theorem}
 \label{thm:strongly-convex}
 Under the assumptions of Theorem~\ref{thm:adaptive-strongly-convex}, run Algorithms~\ref{alg:sc-meta} and~\ref{alg:sc-expert} on $B(\mathbf{x}_0,2D)$ with the surrogates~\eqref{eq:ball-surrogate} and play $\mathbf{x}_t=\Pi_{\X}(\mathbf{y}_t)$ at each round. There exists a constant $C>0$ depending only on $D,G,\mu$ such that for every $\kappa\ge 0$ and every \comparisonsequence{} $\mathbf{u}_{1:T}\in\X^T$,
 \begin{equation}
  \begin{aligned}
   &\text{under the \densefamily{}:}\\
   &\qquad \regret_T^\kappa(\mathbf{u}_{1:T})
   \le C\Bigl[(1+\kappa)\log T+\min\bigl\{T,\,(1+\kappa)^{2/3}T^{1/3}P_T^{2/3}\log^{2/3} T\bigr\}\Bigr],\\[4pt]
   &\text{under the \sparsefamily{}:}\\
   &\qquad \regret_T^\kappa(\mathbf{u}_{1:T})
   \le C\Bigl[(1+\kappa)\log^2 T+\min\bigl\{T,\,(1+\kappa)^{2/3}T^{1/3}P_T^{2/3}\log^{4/3} T\bigr\}\Bigr].
  \end{aligned}
  \label{eq:sc-dynamic-bound}
 \end{equation}
\end{theorem}

\begin{remark}
 Up to a $\log^{2/3} T$ factor in the path-length term, Theorem~\ref{thm:strongly-convex} under the \densefamily{} matches the strongly convex dynamic lower bound in Theorem~\ref{thm:dynamic-lower-bound} across $T$, $P_T$, and $\kappa$.
\end{remark}

\section{Analyses of main results}
\label{sec:analysis}

We now present the core proofs of Theorems~\ref{thm:adaptive-lower-bound}, \ref{thm:dynamic-lower-bound}, and~\ref{thm:adaptive-strongly-convex}, highlighting the technical mechanisms behind our lower and upper bounds. Theorem~\ref{thm:sol-reduction} was proved in Section~\ref{sec:strongly-convex-dynamic}, while the arithmetic verification of Proposition~\ref{prop:gradu-counterexample}, the sparse implementation, and remaining boundary case checks appear in Appendices~\ref{app:lower-bounds} and~\ref{app:strongly-convex}.

\subsection{Proofs of Theorems~\ref{thm:adaptive-lower-bound} and~\ref{thm:dynamic-lower-bound}}
\label{sec:analysis-lower}

Both lower bounds on $\X=[-1,1]$ use the $1$-strongly convex quadratic loss $f_t(x)=\frac{1}{2}(x-Y_t)^2$ with $|f_t'(x)|\le 2$ and random labels $Y_t\in\{-1,+1\}$. Their shared engine is a block-repetition reduction: repeating one fresh label across a block of length $h\le 1+\lfloor\kappa/2\rfloor$ forces within-block switching costs to offset any within-block hitting-cost savings. Let $t_j=(j-1)h+1$ denote the first round of block $j$, which yields the following lemma.

\begin{lemma}
 \label{lem:block-rep}
 Fix $\kappa\ge 0$, an integer block length $h\ge 1$ satisfying $2(h-1)\le\kappa$, and a block of consecutive rounds $\{t_j,\ldots,t_{j+1}-1\}$ on which a single label $Y_{t_j}\in\{-1,+1\}$ is repeated across all $h$ rounds with $f_t(x)=\frac{1}{2}(x-Y_{t_j})^2$. Then for every comparator $\theta\in[-1,1]$ and every decision sequence $x_{1:T}\in[-1,1]^T$, with $z_j=x_{t_j}$,
 \begin{equation}
  \sum_{t=t_j}^{t_{j+1}-1}\bigl[f_t(x_t)-f_t(\theta)+\kappa|x_t-x_{t-1}|\bigr]
  \ge h\bigl[f_{t_j}(z_j)-f_{t_j}(\theta)\bigr].
  \label{eq:sc-block-rep}
 \end{equation}
\end{lemma}

\begin{proof}
Because $|f_t'(x)|\le 2$ on $[-1,1]$ and $2(h-1)\le\kappa$, reacting to the revealed label inside block $j$ saves at most
\[
 \sum_{t=t_j}^{t_{j+1}-1}\bigl[f_t(z_j)-f_t(x_t)\bigr]
 \le 2\sum_{t=t_j}^{t_{j+1}-1}|x_t-z_j|
 \le 2(h-1)\sum_{i=t_j+1}^{t_{j+1}-1}|x_i-x_{i-1}|
 \le\kappa\sum_{i=t_j+1}^{t_{j+1}-1}|x_i-x_{i-1}|.
\]
Dropping the nonnegative entry cost $\kappa|x_{t_j}-x_{t_j-1}|$ and noting $f_t=f_{t_j}$ throughout the block yields~\eqref{eq:sc-block-rep}.
\end{proof}

\begin{proof}[Proof of Theorem~\ref{thm:adaptive-lower-bound}]
Fix a randomized online algorithm, $x_0\in[-1,1]$, and an interval length $\tau\in\{1,\ldots,T\}$. Following the Bernoulli quadratic loss construction of \citet[Section~5]{hazan2014regret}, draw $\rho\sim\mathrm{Unif}[0,1]$ before play independently of the algorithm's randomness and set $\theta=2\rho-1\in[-1,1]$. Set the block length $h=\min\{\tau,1+\lfloor\kappa/2\rfloor\}$ and $m=\lfloor\tau/h\rfloor$, so $2(h-1)\le\kappa$. In each block $j\in\{1,\ldots,m\}$ starting at $t_j$, draw one fresh label $Y_{t_j}\in\{-1,+1\}$ that equals $+1$ with probability $\rho$ and $-1$ with probability $1-\rho$ (hence $\E[Y_{t_j}\mid\rho]=\theta$), and repeat $Y_t=Y_{t_j}$ across all $h$ rounds. On any remaining rounds $t>mh$, set $Y_t=\theta$ so that those rounds incur nonnegative regret against $\theta$.

Let $H_j=(Y_{t_1},\ldots,Y_{t_{j-1}})$ denote the history of the $n=j-1$ previous fresh labels. Repeated labels reveal no extra information about $\rho$, and $Y_{t_j}$ is conditionally independent of $z_j=x_{t_j}$ given $\rho$. Expanding the square and conditioning on $H_j$ gives
\[
 \E\bigl[f_{t_j}(z_j)-f_{t_j}(\theta)\bigr]
 =\frac{1}{2}\E\bigl[(z_j-\theta)^2\bigr]
 \ge\frac{1}{2}\E\bigl[\Var(\theta\mid H_j)\bigr]
 =2\,\E\bigl[\Var(\rho\mid H_j)\bigr].
\]
If $H_j$ contains $n_+$ positive labels out of $n=j-1$ trials, the conjugate posterior is $\mathrm{Beta}(n_++1,n-n_++1)$ with variance $\frac{(n_++1)(n-n_++1)}{(n+2)^2(n+3)}$, and $n_+$ is marginally uniform on $\{0,\ldots,n\}$. Using $\sum_{n_+=0}^{n}(n_++1)(n-n_++1)=\frac{(n+1)(n+2)(n+3)}{6}$, averaging over $n_+$ gives
\[
 \E\bigl[f_{t_j}(z_j)-f_{t_j}(\theta)\bigr]
 \ge\frac{2}{n+1}\sum_{n_+=0}^{n}\frac{(n_++1)(n-n_++1)}{(n+2)^2(n+3)}
 =\frac{1}{3(j+1)}.
\]
Summing Lemma~\ref{lem:block-rep} over $j=1,\ldots,m$ and using $\frac{1}{j+1}\ge\frac{1}{2}\log(1+\frac{1}{j})$ establishes
\begin{equation}
 \E\bigl[\regret_{[1,\tau]}^\kappa(\theta)\bigr]
 \ge\sum_{j=1}^{m}h\,\E\bigl[f_{t_j}(z_j)-f_{t_j}(\theta)\bigr]
 \ge\frac{h}{3}\sum_{j=1}^{m}\frac{1}{j+1}
 \ge\frac{h}{6}\log(1+m).
 \label{eq:sc-fixed-hm}
\end{equation}
Verifying~\eqref{eq:sc-adaptive-lower} from~\eqref{eq:sc-fixed-hm} across the regimes $\tau=1$, $1+\kappa\le\tau$, and $1+\kappa>\tau$ and fixing a deterministic loss sequence via the averaging principle are completed in Appendix~\ref{app:adaptive-lower-bound}.
\end{proof}

\begin{proof}[Proof of Theorem~\ref{thm:dynamic-lower-bound}]
Fix a randomized algorithm and a path-length budget $0\le P\le 2(T-1)$. Retain $f_t(x)=\frac{1}{2}(x-Y_t)^2$, block length $h=\min\{T,1+\lfloor\kappa/2\rfloor\}$, and $m=\lfloor T/h\rfloor$ blocks. Partition the $m$ blocks into $M$ contiguous groups of sizes differing by at most $1$ (Figure~\ref{fig:lower-bound-blocks}), so each group contains at most $b=\lceil m/M\rceil$ blocks with $\frac{m}{M}\le b\le\frac{2m}{M}$, and set $\delta=\frac{1}{8\sqrt{b}}\le\frac{1}{8}$. For each group $k\in\{1,\ldots,M\}$, draw an independent uniform sign $Z_k\in\{-1,+1\}$ and assign comparator $\theta_k=Z_k\delta$ throughout group $k$. Conditional on $Z_k$, each block $j$ in group $k$ draws one fresh label $Y_{t_j}\in\{-1,+1\}$ with mean $\theta_k$ and repeats it across all $h$ rounds. On any tail rounds $t>mh$, keep comparator $\theta_M$ with $Y_t=\theta_M$.

For any block $j$ in group $k$ preceded by $n\le b-1$ fresh labels from group $k$, let $q_+,q_-$ denote the distributions of those $n$ labels under $Z_k=+1$ and $Z_k=-1$. By Bayes' rule and $\frac{2ab}{a+b}\ge\min\{a,b\}$,
\[
 \begin{aligned}
  \E\bigl[\Var(\theta_k\mid H_j)\bigr]
  &=2\delta^2\sum_w\frac{q_+(w)q_-(w)}{q_+(w)+q_-(w)}\\
  &\ge\delta^2\sum_w\min\{q_+(w),q_-(w)\}
  =\delta^2\bigl(1-\TV(q_+,q_-)\bigr).
 \end{aligned}
\]
By independence, $\log\frac{1+\delta}{1-\delta}\le 3\delta$ for $\delta\le\frac{1}{8}$, and Pinsker's inequality,
\[
 \KL(q_+\|q_-)
 =n\delta\log\frac{1+\delta}{1-\delta}
 \le 3b\delta^2
 =\frac{3}{64},
 \qquad
 \TV(q_+,q_-)
 \le\sqrt{\frac{\KL(q_+\|q_-)}{2}}
 <\frac{1}{4}.
\]
Consequently, $\E[f_{t_j}(z_j)-f_{t_j}(\theta_k)]\ge\frac{1}{2}\E[\Var(\theta_k\mid H_j)]\ge\frac{3}{8}\delta^2$. Applying Lemma~\ref{lem:block-rep} to each block and substituting $\delta=\frac{1}{8\sqrt{b}}$ and $\frac{m}{M}\le b\le\frac{2m}{M}$ yields
\begin{equation}
 \E\bigl[\regret_T^\kappa(\mathbf{u}_{1:T})\bigr]
 \ge\frac{3hm}{8}\delta^2
 =\frac{3hm}{512b}
 \ge\frac{3hM}{1024},
 \qquad
 P_T
 \le 2\delta(M-1)
 =\frac{M-1}{4\sqrt{b}}
 \le\frac{M^{3/2}}{4\sqrt{m}}.
 \label{eq:sc-dyn-blocks}
\end{equation}
Setting $M=\min\{m,\lfloor m^{1/3}P^{2/3}\rfloor\}$ when $m^{1/3}P^{2/3}\ge 2$ and $M=1$ otherwise enforces $P_T\le P$ while yielding $hM=\Omega(\min\{T,(1+\kappa)^{2/3}T^{1/3}P^{2/3}\})$. Verifying~\eqref{eq:sc-dynamic-lower} across the parameter regimes, combining this dynamic instance with the stationary bound of Theorem~\ref{thm:adaptive-lower-bound} at $\tau=T$, and applying the averaging principle are completed in Appendix~\ref{app:dynamic-lower-bound}.
\end{proof}

\subsection{Proof of Theorem~\ref{thm:adaptive-strongly-convex}}
\label{sec:analysis-upper}

Recall $G_q=G+\mu D$, $m_{t,i}=\norm{\mathbf{x}_{t,i}-\mathbf{x}_{t-1,i}}$, $\bar{m}_t=\sum_{i=1}^{N}p_{t,i}m_{t,i}$, $\ell_{t,i}=q_t(\mathbf{x}_{t,i})+2\kappa m_{t,i}$, $Z_t=\sum_{i=1}^{N}p_{t,i}\exp(-\eta\ell_{t,i})$, and $B_t=\norm{\sum_{i=1}^{N}(\hat{p}_{t,i}-p_{t,i})\mathbf{x}_{t,i}}$. By the fixed-share weight update~\eqref{eq:fixed-share-weights}, the weights remain valid probability distributions with $p_{t,i}\ge\frac{1}{TN}$ for all $t,i$, and the shared surrogate satisfies $\norm{\nabla q_t(\mathbf{x})}=\norm{\mathbf{g}_t+\mu(\mathbf{x}-\mathbf{x}_t)}\le G_q$ on $\X$.

To analyze any subinterval $[r,s]$ covered by an active expert $i$, we split $q_t(\mathbf{x}_t)-q_t(\mathbf{u})$ into the meta regret relative to expert $i$ and the expert regret relative to $\mathbf{u}$, controlled by the following two lemmas.

\begin{lemma}
 \label{lem:sc-meta}
 Under the learning rate~\eqref{eq:sc-meta-rate}, if the active interval of expert $i$ begins at round $r$ and includes round $s$, then
 \begin{equation}
  \sum_{t=r}^{s}\bigl[q_t(\mathbf{x}_t)-q_t(\mathbf{x}_{t,i})+\kappa\norm{\mathbf{x}_t-\mathbf{x}_{t-1}}\bigr]
  \le\frac{2\kappa G_q}{\mu}H_{s-r}
  +\frac{\log(TN)+1}{\eta}
  +\kappa D\left(1+\frac{s-r}{T}\right).
  \label{eq:sc-meta-lemma}
 \end{equation}
\end{lemma}

\begin{lemma}
 \label{lem:sc-expert}
 If the active interval of expert $i$ begins at round $r$ and includes round $s$, then for every stationary comparator $\mathbf{v}\in\X$,
 \begin{equation}
  \sum_{t=r}^{s}\bigl[q_t(\mathbf{x}_{t,i})-q_t(\mathbf{v})\bigr]\le\frac{G_q^2}{2\mu}H_{s-r+1},
  \qquad
  \sum_{t=r}^{s}m_{t,i}\le\frac{G_q}{\mu}H_{s-r}.
  \label{eq:sc-expert-lemma}
 \end{equation}
\end{lemma}

Lemma~\ref{lem:sc-expert} follows directly from the standard strongly convex OGD regret analysis~\citep[Theorem~1]{hazan2007logarithmic} and projection nonexpansiveness, and its short proof is given in Appendix~\ref{app:expert}. We first prove Lemma~\ref{lem:sc-meta} by isolating its key per-round inequality in Lemma~\ref{lem:one-step}, which we establish immediately afterward.

\begin{proof}[Proof of Lemma~\ref{lem:sc-meta}]
Fix a subinterval $[r,s]\subseteq[1,T]$ and an expert $i$ active on $[r,s]$. For every $t\ge 2$, inserting the intermediate weights $\hat{p}_{t-1,j}$ into $\mathbf{x}_t-\mathbf{x}_{t-1}$ decomposes the output movement into three parts:
\[
 \mathbf{x}_t-\mathbf{x}_{t-1}
 =\sum_{j=1}^{N}p_{t,j}(\mathbf{x}_{t,j}-\mathbf{x}_{t-1,j})
 +\sum_{j=1}^{N}(p_{t,j}-\hat{p}_{t-1,j})\mathbf{x}_{t-1,j}
 +\sum_{j=1}^{N}(\hat{p}_{t-1,j}-p_{t-1,j})\mathbf{x}_{t-1,j}.
\]
From~\eqref{eq:fixed-share-weights}, $p_{t,j}-\hat{p}_{t-1,j}=\frac{1}{T}(\frac{1}{N}-\hat{p}_{t-1,j})$, so the middle term is $\frac{1}{T}$ times the difference of two convex combinations in $\X$ and has norm at most $D/T$. By the triangle inequality, every $t\ge 2$ satisfies $\norm{\mathbf{x}_t-\mathbf{x}_{t-1}}\le\bar{m}_t+B_{t-1}+\frac{D}{T}$. Separating the entry step $\norm{\mathbf{x}_r-\mathbf{x}_{r-1}}\le D$ and summing over $t=r,\ldots,s$ gives
\begin{equation}
 \sum_{t=r}^{s}\norm{\mathbf{x}_t-\mathbf{x}_{t-1}}
 \le D+\sum_{t=r+1}^{s}\left(\bar{m}_t+B_{t-1}+\frac{D}{T}\right)
 \le\sum_{t=r}^{s}(\bar{m}_t+B_t)+D\left(1+\frac{s-r}{T}\right).
 \label{eq:sc-interval-move}
\end{equation}
Multiplying~\eqref{eq:sc-interval-move} by $\kappa$ and summing the per-round inequality~\eqref{eq:sc-one-step} of Lemma~\ref{lem:one-step} (established below) over $t=r,\ldots,s$ yields
\[
 \sum_{t=r}^{s}\bigl[q_t(\mathbf{x}_t)+\kappa\norm{\mathbf{x}_t-\mathbf{x}_{t-1}}\bigr]
 \le-\frac{1}{\eta}\sum_{t=r}^{s}\log Z_t+\kappa D\left(1+\frac{s-r}{T}\right).
\]

By fixed-share telescoping~\citep{herbster1998tracking}, since $-\log Z_t-\eta\ell_{t,i}=\log(\hat{p}_{t,i}/p_{t,i})$, $p_{r,i}\ge\frac{1}{TN}$, $\hat{p}_{s,i}\le 1$, and $p_{t+1,i}\ge(1-\frac{1}{T})\hat{p}_{t,i}$ with $s-r\le T-1$, we have
\[
 \begin{aligned}
  \sum_{t=r}^{s}\left(-\frac{1}{\eta}\log Z_t-\ell_{t,i}\right)
  &=\frac{1}{\eta}\left(\log\frac{\hat{p}_{s,i}}{p_{r,i}}+\sum_{t=r}^{s-1}\log\frac{\hat{p}_{t,i}}{p_{t+1,i}}\right)\\
  &\le\frac{\log(TN)+(s-r)\log\frac{T}{T-1}}{\eta}
  \le\frac{\log(TN)+1}{\eta}.
 \end{aligned}
\]
Substituting $\ell_{t,i}=q_t(\mathbf{x}_{t,i})+2\kappa m_{t,i}$ and the expert movement bound $\sum_{t=r}^{s}m_{t,i}\le\frac{G_q}{\mu}H_{s-r}$ from Lemma~\ref{lem:sc-expert} gives
\[
 \sum_{t=r}^{s}\bigl[q_t(\mathbf{x}_t)-q_t(\mathbf{x}_{t,i})+\kappa\norm{\mathbf{x}_t-\mathbf{x}_{t-1}}\bigr]
 \le\sum_{t=r}^{s}\left(-\frac{1}{\eta}\log Z_t-\ell_{t,i}\right)+2\kappa\sum_{t=r}^{s}m_{t,i}+\kappa D\left(1+\frac{s-r}{T}\right),
\]
which establishes~\eqref{eq:sc-meta-lemma}.
\end{proof}

We now state and prove Lemma~\ref{lem:one-step}, which eliminates any $O(\eta)$ per-round residual by balancing strong convexity and the doubled movement penalty against both variance terms and the weight-update movement $B_t$.

\begin{lemma}
 \label{lem:one-step}
 Under the learning rate~\eqref{eq:sc-meta-rate}, every round $t\in\{1,\ldots,T\}$ satisfies
 \begin{equation}
  q_t(\mathbf{x}_t)+\kappa\bar{m}_t+\kappa B_t\le-\frac{1}{\eta}\log Z_t.
  \label{eq:sc-one-step}
 \end{equation}
\end{lemma}

\begin{proof}[Proof of Lemma~\ref{lem:one-step}]
Set $\bar{q}_t=\sum_{i=1}^{N}p_{t,i}q_t(\mathbf{x}_{t,i})$ and $\bar{\ell}_t=\bar{q}_t+2\kappa\bar{m}_t$. Since $\mathbf{x}_t=\sum_{i=1}^{N}p_{t,i}\mathbf{x}_{t,i}$, applying Definition~\ref{def:strong-convexity} to $q_t$ at $\mathbf{x}_t$ with weight $p_{t,i}$ and summing over $i=1,\ldots,N$ cancels the linear term $\sum_{i=1}^{N}p_{t,i}\inner{\nabla q_t(\mathbf{x}_t),\mathbf{x}_{t,i}-\mathbf{x}_t}=0$, yielding
\begin{equation}
 q_t(\mathbf{x}_t)
 \le\sum_{i=1}^{N}p_{t,i}q_t(\mathbf{x}_{t,i})-\frac{\mu}{2}\sum_{i=1}^{N}p_{t,i}\norm{\mathbf{x}_{t,i}-\mathbf{x}_t}^2
 =\bar{q}_t-\frac{\mu}{2}\sum_{i=1}^{N}p_{t,i}\norm{\mathbf{x}_{t,i}-\mathbf{x}_t}^2.
 \label{eq:sc-jensen}
\end{equation}

Next, we bound the mixing gap $\bar{\ell}_t+\frac{1}{\eta}\log Z_t$. By $G_q$-Lipschitzness of $q_t$, the pairwise variance identity $\Var_{\mathbf{p}_t}[X]=\frac{1}{2}\sum_{i,j}p_{t,i}p_{t,j}(X_i-X_j)^2$, and $0\le m_{t,i}\le D$, the variances of $q_t(\mathbf{x}_{t,i})$ and $m_{t,i}$ satisfy
\[
 \begin{aligned}
  \Var_{\mathbf{p}_t}\bigl[q_t(\mathbf{x}_{t,i})\bigr]
  &=\frac{1}{2}\sum_{1\le i,j\le N}p_{t,i}p_{t,j}\bigl(q_t(\mathbf{x}_{t,i})-q_t(\mathbf{x}_{t,j})\bigr)^2\\
  &\le\frac{G_q^2}{2}\sum_{1\le i,j\le N}p_{t,i}p_{t,j}\norm{\mathbf{x}_{t,i}-\mathbf{x}_{t,j}}^2
  =G_q^2\sum_{i=1}^{N}p_{t,i}\norm{\mathbf{x}_{t,i}-\mathbf{x}_t}^2,\\
  \Var_{\mathbf{p}_t}[m_{t,i}]
  &\le\E_{\mathbf{p}_t}[m_{t,i}^2]
  \le D\E_{\mathbf{p}_t}[m_{t,i}]
  =D\bar{m}_t.
 \end{aligned}
\]
Applying $(a+b)^2\le 2a^2+2b^2$ gives
\begin{equation}
 \Var_{\mathbf{p}_t}[\ell_{t,i}]
 \le 2\Var_{\mathbf{p}_t}\bigl[q_t(\mathbf{x}_{t,i})\bigr]+8\kappa^2\Var_{\mathbf{p}_t}[m_{t,i}]
 \le 2G_q^2\sum_{i=1}^{N}p_{t,i}\norm{\mathbf{x}_{t,i}-\mathbf{x}_t}^2+8\kappa^2 D\bar{m}_t.
 \label{eq:sc-var-ell}
\end{equation}
Since $|\ell_{t,i}-\bar{\ell}_t|\le D(G_q+2\kappa)$, the first branch of~\eqref{eq:sc-meta-rate} ensures $|\eta(\ell_{t,i}-\bar{\ell}_t)|\le 1$. Combining $e^v\le 1+v+\frac{e}{2}v^2$ for $|v|\le 1$ and $\log(1+z)\le z$ with $\E_{\mathbf{p}_t}[\ell_{t,i}-\bar{\ell}_t]=0$ and~\eqref{eq:sc-var-ell} yields
\begin{equation}
 \begin{aligned}
  \bar{\ell}_t+\frac{1}{\eta}\log Z_t
  &=\frac{1}{\eta}\log\E_{\mathbf{p}_t}\bigl[\exp(-\eta(\ell_{t,i}-\bar{\ell}_t))\bigr]\\
  &\le\frac{1}{\eta}\log\!\left(1-\eta\E_{\mathbf{p}_t}[\ell_{t,i}-\bar{\ell}_t]+\frac{e\eta^2}{2}\E_{\mathbf{p}_t}\bigl[(\ell_{t,i}-\bar{\ell}_t)^2\bigr]\right)\\
  &\le\frac{e\eta}{2}\Var_{\mathbf{p}_t}[\ell_{t,i}]
  \le e\eta G_q^2\sum_{i=1}^{N}p_{t,i}\norm{\mathbf{x}_{t,i}-\mathbf{x}_t}^2+4e\eta\kappa^2 D\bar{m}_t.
 \end{aligned}
 \label{eq:sc-mixing-gap}
\end{equation}

To bound $B_t$, define the shifted exponential weights $w_{t,i}=\exp(-\eta(\ell_{t,i}-\min_j\ell_{t,j}))\in[e^{-1},1]$ and $\widetilde{Z}_t=\sum_{i=1}^{N}p_{t,i}w_{t,i}\ge e^{-1}$, so that $\hat{p}_{t,i}=p_{t,i}w_{t,i}/\widetilde{Z}_t$. Direct expansion of the right-hand side verifies the exact pairwise representation
\begin{equation}
 \sum_{i=1}^{N}(\hat{p}_{t,i}-p_{t,i})\mathbf{x}_{t,i}
 =\frac{1}{2\widetilde{Z}_t}\sum_{1\le i,j\le N}p_{t,i}p_{t,j}(w_{t,i}-w_{t,j})(\mathbf{x}_{t,i}-\mathbf{x}_{t,j}).
 \label{eq:weight-pairwise}
\end{equation}
Because $x\mapsto e^{-\eta x}$ is $\eta$-Lipschitz on $[0,\infty)$, we have $|w_{t,i}-w_{t,j}|\le\eta G_q\norm{\mathbf{x}_{t,i}-\mathbf{x}_{t,j}}+2\eta\kappa(m_{t,i}+m_{t,j})$. By the triangle inequality on~\eqref{eq:weight-pairwise}, together with $\widetilde{Z}_t^{-1}\le e$, $\norm{\mathbf{x}_{t,i}-\mathbf{x}_{t,j}}\le D$, and $\sum_{i,j}p_{t,i}p_{t,j}(m_{t,i}+m_{t,j})=2\bar{m}_t$, we obtain
\begin{equation}
 \begin{aligned}
  B_t
  &\le\frac{1}{2\widetilde{Z}_t}\sum_{1\le i,j\le N}p_{t,i}p_{t,j}|w_{t,i}-w_{t,j}|\norm{\mathbf{x}_{t,i}-\mathbf{x}_{t,j}}\\
  &\le\frac{e\eta}{2}\sum_{1\le i,j\le N}p_{t,i}p_{t,j}\bigl(G_q\norm{\mathbf{x}_{t,i}-\mathbf{x}_{t,j}}+2\kappa(m_{t,i}+m_{t,j})\bigr)\norm{\mathbf{x}_{t,i}-\mathbf{x}_{t,j}}\\
  &\le\frac{e\eta G_q}{2}\sum_{1\le i,j\le N}p_{t,i}p_{t,j}\norm{\mathbf{x}_{t,i}-\mathbf{x}_{t,j}}^2+e\eta\kappa D\sum_{1\le i,j\le N}p_{t,i}p_{t,j}(m_{t,i}+m_{t,j})\\
  &=e\eta G_q\sum_{i=1}^{N}p_{t,i}\norm{\mathbf{x}_{t,i}-\mathbf{x}_t}^2+2e\eta\kappa D\bar{m}_t.
 \end{aligned}
 \label{eq:sc-bt-bound}
\end{equation}

Finally, substituting $\bar{q}_t=\bar{\ell}_t-2\kappa\bar{m}_t$ together with~\eqref{eq:sc-jensen}, \eqref{eq:sc-mixing-gap}, and $\kappa$ times~\eqref{eq:sc-bt-bound} yields
\[
 \begin{aligned}
  q_t(\mathbf{x}_t)+\kappa\bar{m}_t+\kappa B_t+\frac{1}{\eta}\log Z_t
  &=\bigl(q_t(\mathbf{x}_t)-\bar{q}_t\bigr)+\left(\bar{\ell}_t+\frac{1}{\eta}\log Z_t\right)-\kappa\bar{m}_t+\kappa B_t\\
  &\le\left(-\frac{\mu}{2}+e\eta G_q(G_q+\kappa)\right)\sum_{i=1}^{N}p_{t,i}\norm{\mathbf{x}_{t,i}-\mathbf{x}_t}^2\\
  &\quad+(-\kappa+6e\eta\kappa^2 D)\bar{m}_t
  \le 0,
 \end{aligned}
\]
where the final inequality invokes the last two branches of~\eqref{eq:sc-meta-rate}. When $\kappa=0$, every term involving $\bar{m}_t$ vanishes, so the inequality remains valid.
\end{proof}

\begin{proof}[Proof of Theorem~\ref{thm:adaptive-strongly-convex}]
Fix $\kappa\ge 0$, a target interval $I=[r,s]\subseteq[1,T]$ of length $\tau=s-r+1$, and any stationary comparator $\mathbf{u}\in\X$. Under Assumptions~\ref{ass:diameter} and~\ref{ass:subgradients}, every round satisfies $f_t(\mathbf{x}_t)-f_t(\mathbf{u})\le GD$ and $\kappa\norm{\mathbf{x}_t-\mathbf{x}_{t-1}}\le\kappa D$, giving the linear cap $\regret_I^\kappa(\mathbf{u})\le(G+\kappa)D\tau$.

Now consider any subinterval $[r',s']\subseteq[1,T]$ of length $\tau'=s'-r'+1$ lying inside the active interval $[r_i,s_i]$ of an expert $i$ with $r_i=r'$. Using $f_t(\mathbf{x}_t)-f_t(\mathbf{u})\le q_t(\mathbf{x}_t)-q_t(\mathbf{u})$ and adding~\eqref{eq:sc-meta-lemma} of Lemma~\ref{lem:sc-meta} and~\eqref{eq:sc-expert-lemma} of Lemma~\ref{lem:sc-expert} to cancel $q_t(\mathbf{x}_{t,i})$ yields
\[
 \regret_{[r',s']}^\kappa(\mathbf{u})
 \le\frac{G_q^2}{2\mu}H_{\tau'}+\frac{2\kappa G_q}{\mu}H_{\tau'-1}
 +\frac{\log(TN)+1}{\eta}+\kappa D\left(1+\frac{\tau'-1}{T}\right).
\]
From the learning rate~\eqref{eq:sc-meta-rate}, $\eta^{-1}=O(1+\kappa)$. Together with $H_{\tau'-1}\le H_{\tau'}\le 1+\log T$, $N\le 2T$, and $T\ge 2$, we have $1\le(\log T)/\log 2$ and hence $\regret_{[r',s']}^\kappa(\mathbf{u})\le C_0(1+\kappa)\log T$ for a constant $C_0>0$ depending only on $D,G,\mu$.

Under the \densefamily{}, every interval $I=[r,s]$ is covered by the single expert with $r_i=r$, so $\regret_I^\kappa(\mathbf{u})\le C_0(1+\kappa)\log T$. Under the \sparsefamily{}, \citet[Lemma~1.2]{daniely2015adaptive} partition $I$ into at most $2\lceil\log_2(\tau+1)\rceil$ disjoint intervals in $\mathcal{I}$, whose regret sums to $O((1+\kappa)(1+\log\tau)\log T)$. Combining both bounds with the linear cap $(G+\kappa)D\tau$ establishes~\eqref{eq:sc-adaptive-bound}.
\end{proof}

\section{Conclusion}
\label{sec:conclusion}

In this paper, we studied strongly convex smoothed online learning and characterized both strongly adaptive regret and \dynamicregret{}. We refuted an earlier $\Omega(\sqrt{T})$ strongly convex adaptive lower-bound claim and established new lower bounds for both metrics. We then developed a strongly adaptive algorithm and paired it with a SOL adaptation of the unbiased random comparator sequence reduction, attaining strongly adaptive and dynamic regret upper bounds that match our lower bounds up to logarithmic factors.

Several directions remain open for future work. Eliminating the remaining logarithmic factors between our upper and lower bounds, namely the $\log T/\log(1+\tau/(1+\kappa))$ gap on short subintervals and the extra $\log^{2/3} T$ factor in dynamic regret, would sharpen the theoretical characterization further. It would also be valuable to remove the reliance on prior knowledge of the strong convexity parameter and constant switching coefficient, for instance by designing universal algorithms~\citep{zhang2025dual} or handling time-varying switching costs~\citep{jacobsen2026strongly}.

\section*{AI Statement}

Large language models, specifically GPT-6.2 and Gemini 4, were used to assist with early-stage exploration of proof techniques, checking the coverage of related work, and polishing the writing of the manuscript. All theoretical claims, mathematical proofs, citations, and final text were carefully verified by the authors, who take full responsibility for the contents of this paper.

\bibliography{references}
\clearpage
\appendix
\section{Remaining proofs for Section~\ref{sec:lower-bounds}}
\label{app:lower-bounds}

This appendix provides the proof of Proposition~\ref{prop:gradu-counterexample} (Appendix~\ref{app:gradu-lower-bound}) and completes the parameter-regime verification for Theorems~\ref{thm:adaptive-lower-bound} and~\ref{thm:dynamic-lower-bound} from Section~\ref{sec:analysis-lower} (Appendices~\ref{app:adaptive-lower-bound} and~\ref{app:dynamic-lower-bound}).

\subsection{Proof of Proposition~\ref{prop:gradu-counterexample}}
\label{app:gradu-lower-bound}

\citet[Lemma~A.9]{gradu2022adaptive} take $\X=[-1,1]$, denote by $R$ the worst-case switching-free adaptive regret, and divide the first $ML$ rounds into $M=\lfloor T/L\rfloor$ blocks of length $L=\lceil 4R\rceil$. Set $f_t(x)=(x-\sigma_t)^2$ with $\sigma_t$ alternating between $+1$ and $-1$ across blocks. Each block has minimum loss zero, so the learner incurs hitting loss at most $R$ per block, and at least one output per block lies within distance $1/2$ of $\sigma_t$. Consecutive block outputs are therefore separated by at least $1$, and total movement is at least $M-1=\Omega(T/R)$. Theorem~A.5 then treats this movement directly as a lower bound on full-horizon regret at $\kappa=1$ and balances $R$ against $\Omega(T/R)$ to claim $\Omega(\sqrt{T})$.

For the counterexample in Proposition~\ref{prop:gradu-counterexample}, take $\X=[-1,1]$, fix $a,\kappa>0$, an even integer $M\ge 2$, and $L\ge 2$, and set $T=ML$ with $f_t(x)=a(x-\sigma_t)^2$, where $\sigma_t=+1$ on odd blocks and $\sigma_t=-1$ on even blocks. Each $f_t$ is $2a$-strongly convex with $|f_t'(x)|\le 4a$. Notice that for $t\ge 2$, the learner observes $f_{t-1}'(x_{t-1})=2a(x_{t-1}-\sigma_{t-1})$ and thus recovers $\sigma_{t-1}=x_{t-1}-\frac{1}{2a}f_{t-1}'(x_{t-1})$. Hence $x_0=x_1=1$ and $x_t=\sigma_{t-1}$ ($t\ge 2$) define a valid causal rule.

In the first block ($1\le t\le L$), $x_t=\sigma_t=+1$ incurs zero hitting loss and zero movement. At each of the $M-1$ block switches, the learner pays hitting loss $a(-\sigma_t-\sigma_t)^2=4a$ on the first round of the new block with zero movement (since $L\ge 2$), moves distance $2$ on the second round at switching cost $2\kappa$ and zero hitting loss, and pays zero thereafter. Because positive and negative blocks appear equally often, the best stationary comparator on $[1,T]$ is $u=0$ with cumulative loss $aT$, so
\[
 \begin{aligned}
  \sum_{t=1}^{T}|x_t-x_{t-1}|
  &=0+\sum_{k=1}^{M-1}2
  =2(M-1),\\
  \sum_{t=1}^{T}\bigl[f_t(x_t)-f_t(0)\bigr]
  &=4a(M-1)-aT,\\
  \regret_{[1,T]}^\kappa(0)
  &=\sum_{t=1}^{T}\bigl[f_t(x_t)-f_t(0)\bigr]+\kappa\sum_{t=1}^{T}|x_t-x_{t-1}|\\
  &=4a(M-1)-aT+2\kappa(M-1)
  =(4a+2\kappa)(M-1)-aT.
 \end{aligned}
\]
This proves~\eqref{eq:gradu-cancellation}. Whenever $L$ is fixed with $aL>4a+2\kappa$, cumulative movement $2(M-1)=2(T/L-1)$ grows linearly in $T$, whereas
\[
 \regret_{[1,T]}^\kappa(0)
 =(4a+2\kappa)(M-1)-aML
 =(4a+2\kappa-aL)M-(4a+2\kappa)
 <0
\]
is strictly negative of order $-\Omega(T)$.
Moreover, under the block-length requirement $aL\ge 4R$ ensuring that $\sum_{t\in\mathrm{block}} f_t(x_t)\le R$ forces an output within $1/2$ of $\sigma_t$, any $R\ge a+\kappa/2$ implies $aL\ge 4R\ge 4a+2\kappa$, so
\[
 \regret_{[1,T]}^\kappa(0)
 =(4a+2\kappa-aL)M-(4a+2\kappa)
 \le -(4a+2\kappa)
 <0,
\]
and~\eqref{eq:gradu-cancellation} remains strictly negative.\jmlrQED

\subsection{Regime verification for Theorem~\ref{thm:adaptive-lower-bound}}
\label{app:adaptive-lower-bound}

Recall from Section~\ref{sec:analysis-lower} that $h=\min\{\tau,\,1+\lfloor\kappa/2\rfloor\}$, $m=\lfloor\tau/h\rfloor$, and~\eqref{eq:sc-fixed-hm} gives $\E[\regret_{[1,\tau]}^\kappa(\theta)]\ge\frac{h}{6}\log(1+m)$. When $\tau\ge 2$, we have $m\ge\frac{\tau}{2h}$ and $1+\lfloor\kappa/2\rfloor\ge\frac{1+\kappa}{3}$. We verify~\eqref{eq:sc-adaptive-lower} across all parameter regimes:
\begin{itemize}
 \item If $\tau=1$, then $h=m=1$, and since $\log(1+x)\le x$,
 \[
  \E\bigl[\regret_{[1,1]}^\kappa(\theta)\bigr]
  \ge\frac{1}{6}
  >\frac{1}{36}
  \ge\frac{1}{36}(1+\kappa)\log\!\left(1+\frac{1}{1+\kappa}\right).
 \]
 \item If $\tau\ge 2$ and $1+\kappa\le\tau$, then $h\ge\frac{1+\kappa}{3}$ and $m\ge\frac{\tau}{2(1+\kappa)}$. Together with $\log(1+a/2)\ge\frac{1}{2}\log(1+a)$,~\eqref{eq:sc-fixed-hm} gives
 \[
  \E\bigl[\regret_{[1,\tau]}^\kappa(\theta)\bigr]
  \ge\frac{h}{6}\log(1+m)
  \ge\frac{1+\kappa}{18}\log\!\left(1+\frac{\tau}{2(1+\kappa)}\right)
  \ge\frac{1}{36}(1+\kappa)\log\!\left(1+\frac{\tau}{1+\kappa}\right).
 \]
 \item If $\tau\ge 2$ and $1+\kappa>\tau$, then $h\ge\frac{\tau}{3}$ and $m\ge 1$, so~\eqref{eq:sc-fixed-hm} yields
 \[
  \E\bigl[\regret_{[1,\tau]}^\kappa(\theta)\bigr]
  \ge\frac{h}{6}\log(1+m)
  \ge\frac{\tau\log 2}{18}
  \ge\frac{\tau}{36}
  \ge\frac{1}{36}(1+\kappa)\log\!\left(1+\frac{\tau}{1+\kappa}\right).
 \]
\end{itemize}
Because $\SAregret^\kappa(T,\tau)\ge\regret_{[1,\tau]}^\kappa(\theta)$ and $\theta$ is fixed once $(\rho,Y_{1:\tau})$ are realized, taking expectations over $(\rho,Y_{1:\tau})$ and applying the averaging principle fixes a deterministic loss sequence $f_{1:T}$ attaining~\eqref{eq:sc-adaptive-lower}.\jmlrQED

\subsection{Regime verification for Theorem~\ref{thm:dynamic-lower-bound}}
\label{app:dynamic-lower-bound}

Recall from Section~\ref{sec:analysis-lower} that $h=\min\{T,\,1+\lfloor\kappa/2\rfloor\}$, $m=\lfloor T/h\rfloor$, and~\eqref{eq:sc-dyn-blocks} gives $\E[\regret_T^\kappa(\mathbf{u}_{1:T})]\ge\frac{3hM}{1024}$ with $P_T\le\frac{M^{3/2}}{4\sqrt{m}}$. Setting $M=\min\{m,\lfloor m^{1/3}P^{2/3}\rfloor\}$ if $m^{1/3}P^{2/3}\ge 2$ and $M=1$ otherwise ensures $P_T\le P$ in both cases. We verify the lower bound on $hM$ across all parameter regimes:
\begin{itemize}
 \item If $1+\kappa>T$, then $h\ge\frac{T}{3}$ and $M\ge 1$, so $hM\ge\frac{T}{3}\ge\frac{1}{6}\min\{T,\,(1+\kappa)^{2/3}T^{1/3}P^{2/3}\}$.
 \item If $1+\kappa\le T$ and $m^{1/3}P^{2/3}<2$, then $h\ge\frac{1+\kappa}{3}$, $hm\ge\frac{T}{2}$, and $M=1$, which give
 \[
  (1+\kappa)^{2/3}T^{1/3}P^{2/3}
  \le(3h)^{2/3}(2hm)^{1/3}P^{2/3}
  =18^{1/3}h m^{1/3}P^{2/3}
  <2\cdot 18^{1/3}h
  <6hM.
 \]
 \item If $1+\kappa\le T$ and $m^{1/3}P^{2/3}\ge 2$, then $M\ge\frac{1}{2}\min\{m,m^{1/3}P^{2/3}\}$, and therefore
 \[
  \begin{aligned}
   hM
   &\ge\frac{1}{2}\min\bigl\{hm,\;h m^{1/3}P^{2/3}\bigr\}\\
   &\ge\frac{1}{2}\min\!\left\{\frac{T}{2},\;\frac{(1+\kappa)^{2/3}T^{1/3}P^{2/3}}{18^{1/3}}\right\}
   \ge\frac{1}{6}\min\Bigl\{T,\,(1+\kappa)^{2/3}T^{1/3}P^{2/3}\Bigr\}.
  \end{aligned}
 \]
\end{itemize}
Substituting into~\eqref{eq:sc-dyn-blocks} yields $\E[\regret_T^\kappa(\mathbf{u}_{1:T})]\ge\frac{1}{2048}\min\{T,\,(1+\kappa)^{2/3}T^{1/3}P^{2/3}\}$. Meanwhile, the stationary construction of Theorem~\ref{thm:adaptive-lower-bound} at $\tau=T$ has $P_T=0\le P$ and expected regret at least $\frac{1}{36}(1+\kappa)\log(1+\frac{T}{1+\kappa})$. Selecting whichever of these two constructions achieves the larger expected regret, which is at least half their sum, and applying the averaging principle establishes~\eqref{eq:sc-dynamic-lower}.\jmlrQED

\section{Remaining proofs for Section~\ref{sec:algorithm-strongly-convex}}
\label{app:strongly-convex}

This appendix proves Lemma~\ref{lem:sc-expert} (Appendix~\ref{app:expert}), details the $O(\log T)$ implementation of the \sparsefamily{} (Appendix~\ref{app:sparse-implementation}), and completes the boundary case analysis for Theorem~\ref{thm:strongly-convex} (Appendix~\ref{app:sc-dynamic-proof}).

\subsection{Proof of Lemma~\ref{lem:sc-expert}}
\label{app:expert}

\begin{proof}
Fix an expert $i$ whose active interval starts at round $r$ and covers round $s$, together with a stationary comparator $\mathbf{v}\in\X$. During rounds $t\in[r,s]$, Algorithm~\ref{alg:sc-expert} runs standard projected OGD with step sizes $1/(\mu(t-r+1))$ on the $\mu$-strongly convex surrogates $q_t$ satisfying $\norm{\nabla q_t(\mathbf{x})}\le G_q$. By the strongly convex OGD regret bound of \citet[Theorem~1]{hazan2007logarithmic},
\[
 \sum_{t=r}^{s}\bigl[q_t(\mathbf{x}_{t,i})-q_t(\mathbf{v})\bigr]
 \le\sum_{t=r}^{s}\frac{G_q^2}{2\mu(t-r+1)}
 =\frac{G_q^2}{2\mu}H_{s-r+1},
\]
which establishes the first inequality in~\eqref{eq:sc-expert-lemma}.

For the cumulative movement bound, because the expert outputs $\mathbf{x}_0$ before and at round $r$, we have $m_{r,i}=0$. For $r<t\le s$, nonexpansiveness of the Euclidean projection $\Pi_{\X}$ yields
\[
 m_{t,i}
 =\norm*{\Pi_{\X}\!\left(\mathbf{x}_{t-1,i}-\frac{\nabla q_{t-1}(\mathbf{x}_{t-1,i})}{\mu(t-r)}\right)-\Pi_{\X}(\mathbf{x}_{t-1,i})}
 \le\frac{\norm{\nabla q_{t-1}(\mathbf{x}_{t-1,i})}}{\mu(t-r)}
 \le\frac{G_q}{\mu(t-r)}.
\]
Summing over $t=r,\ldots,s$ gives $\sum_{t=r}^{s}m_{t,i}\le\frac{G_q}{\mu}H_{s-r}$ and completes the proof.
\end{proof}

\subsection{Implementation of the sparse arrangement in \texorpdfstring{$O(\log T)$}{O(log T)} space and computation}
\label{app:sparse-implementation}

Equation~\eqref{eq:gc-intervals} defines $N<2T$ experts, all initialized before play and partitioned by their activity state. In any round $t$, each length level $k\in\{0,\ldots,\lfloor\log_2 T\rfloor\}$ has at most one active expert and at most one expert whose active interval ended in round $t-1$. The \master{} stores the current point, previous point, and individual weight of these $O(\log T)$ experts explicitly. All remaining experts are maintained in two aggregate groups:
\begin{itemize}
 \item \emph{Not-yet-active group.} Every expert in this group has always output $\mathbf{x}_0$ with zero movement, and all members share the same initial weight and identical past update costs. It therefore suffices to store the group size and either the common individual weight or the total group weight. When an expert enters its active interval at round $t=r_i$, we remove it from this group and track it individually from $\mathbf{x}_0$.
 \item \emph{Resetting experts and retired group.} When an expert leaves its active interval and returns to $\mathbf{x}_0$ at round $t=s_i+1$, we compute its return movement $\norm{\mathbf{x}_0-\mathbf{x}_{s_i,i}}$ individually and include it in the round-$(s_i+1)$ update cost. After the weight update for that round, the expert merges into the retired group. Thereafter, every member outputs $\mathbf{x}_0$ with zero movement, so it suffices to maintain the group count $n_{\mathrm{grp}}$ and total group weight $W_{\mathrm{grp}}=\sum_{i\in\mathrm{grp}}p_{t,i}$.
\end{itemize}

For either inactive group, every member has round-$t$ update cost $q_t(\mathbf{x}_0)$, so the group contributes $W_{\mathrm{grp}}\exp(-\eta q_t(\mathbf{x}_0))$ to the normalization factor $Z_t$ and $W_{\mathrm{grp}}\mathbf{x}_0$ to the \playedpoint{} $\mathbf{x}_t$. A sum of~\eqref{eq:fixed-share-weights} over all members of the group gives the exact next-round group weight
\begin{equation}
 W_{\mathrm{grp}}'
 =\left(1-\frac{1}{T}\right)\frac{\exp(-\eta q_t(\mathbf{x}_0))}{Z_t}\,W_{\mathrm{grp}}+\frac{n_{\mathrm{grp}}}{TN}.
 \label{eq:grouped-update}
\end{equation}
Equation~\eqref{eq:grouped-update} produces the exact same update as an individual application of~\eqref{eq:fixed-share-weights} to every expert followed by summation. Consequently, the \sparsefamily{} maintains only $O(\log T)$ individual expert states per round (each of size $O(d)$ real numbers), performs $O(\log T)$ projections onto $\X$ per round under Theorem~\ref{thm:adaptive-strongly-convex}, and under Theorem~\ref{thm:strongly-convex} requires only radial projections onto $B(\mathbf{x}_0,2D)$ for active experts together with a single projection onto $\X$ and a single subgradient query per round.

\subsection{Completion of the proof of Theorem~\ref{thm:strongly-convex}}
\label{app:sc-dynamic-proof}

On $B(\mathbf{x}_0,2D)$ of diameter $4D$, each surrogate $Q_t$ in~\eqref{eq:ball-surrogate} is $\mu$-strongly convex with $\norm{\nabla Q_t(\mathbf{z})}=\norm{\mathbf{b}_t+\mu(\mathbf{z}-\mathbf{x}_t)}\le G+3\mu D$. Expanding $\norm{\mathbf{z}-\mathbf{x}_t}^2$ around $\mathbf{y}_t$ using $\nabla Q_t(\mathbf{y}_t)=\mathbf{b}_t+\mu(\mathbf{y}_t-\mathbf{x}_t)$ confirms that the shared surrogate~\eqref{eq:sc-surrogate} built inside Algorithm~\ref{alg:sc-meta} matches $Q_t(\mathbf{z})-Q_t(\mathbf{y}_t)$ identically:
\[
 \begin{aligned}
  \inner{\nabla Q_t(\mathbf{y}_t),\mathbf{z}-\mathbf{y}_t}+\frac{\mu}{2}\norm{\mathbf{z}-\mathbf{y}_t}^2
  &=\inner{\mathbf{b}_t,\mathbf{z}-\mathbf{y}_t}+\mu\inner{\mathbf{y}_t-\mathbf{x}_t,\mathbf{z}-\mathbf{y}_t}+\frac{\mu}{2}\norm{\mathbf{z}-\mathbf{y}_t}^2\\
  &=\inner{\mathbf{b}_t,\mathbf{z}-\mathbf{y}_t}+\frac{\mu}{2}\norm{\mathbf{z}-\mathbf{x}_t}^2-\frac{\mu}{2}\norm{\mathbf{y}_t-\mathbf{x}_t}^2\\
  &=Q_t(\mathbf{z})-Q_t(\mathbf{y}_t).
 \end{aligned}
\]
Hence Theorem~\ref{thm:adaptive-strongly-convex} on $B(\mathbf{x}_0,2D)$ establishes the interval bound~\eqref{eq:ball-interval-assumption} of Theorem~\ref{thm:sol-reduction} with
\[
 A_T=\begin{cases}
  C_1(1+\kappa)\log T & \text{for the \densefamily{}},\\[4pt]
  C_1(1+\kappa)\log^2 T & \text{for the \sparsefamily{}},
 \end{cases}
\]
for a constant $C_1>0$ depending only on $D,G,\mu$. Applying Theorem~\ref{thm:sol-reduction} gives $\regret_T^\kappa(\mathbf{u}_{1:T})\le A_T(1+P_T/\epsilon)+\frac{\mu}{2}T\epsilon^2$ for every $\epsilon\in(0,D]$.

To handle the boundary regime where the unconstrained minimizer exceeds $D$, we also establish the fixed-point bound $\regret_T^\kappa(\mathbf{u}_{1:T})\le A_T+GDT$. Splitting $f_t(\mathbf{x}_t)-f_t(\mathbf{u}_t)=[f_t(\mathbf{x}_t)-f_t(\mathbf{x}_0)]+[f_t(\mathbf{x}_0)-f_t(\mathbf{u}_t)]$ and combining $f_t(\mathbf{x}_t)-f_t(\mathbf{x}_0)\le Q_t(\mathbf{y}_t)-Q_t(\mathbf{x}_0)$ with projection nonexpansiveness $\norm{\mathbf{x}_t-\mathbf{x}_{t-1}}\le\norm{\mathbf{y}_t-\mathbf{y}_{t-1}}$ allows~\eqref{eq:ball-interval-assumption} of Theorem~\ref{thm:sol-reduction} at $\mathbf{v}=\mathbf{x}_0$ over $[1,T]$ to cap $\sum_{t=1}^{T}[f_t(\mathbf{x}_t)-f_t(\mathbf{x}_0)+\kappa\norm{\mathbf{x}_t-\mathbf{x}_{t-1}}]$ by $A_T$. Since Assumptions~\ref{ass:diameter} and~\ref{ass:subgradients} give $f_t(\mathbf{x}_0)-f_t(\mathbf{u}_t)\le GD$ in each round, summing over $t=1,\ldots,T$ yields $\regret_T^\kappa(\mathbf{u}_{1:T})\le A_T+GDT$.

We now choose $\epsilon\in(0,D]$ by cases:
\begin{itemize}
 \item If $P_T=0$, let $\epsilon\downarrow 0$ in~\eqref{eq:sol-reduction} of Theorem~\ref{thm:sol-reduction} to obtain $\regret_T^\kappa(\mathbf{u}_{1:T})\le A_T$.
 \item If $P_T>0$ and $\epsilon^*:=(A_T P_T/(\mu T))^{1/3}\le D$, set $\epsilon=\epsilon^*$ in~\eqref{eq:sol-reduction} of Theorem~\ref{thm:sol-reduction} to obtain
 \[
  \regret_T^\kappa(\mathbf{u}_{1:T})
  \le A_T+\frac{A_T P_T}{\epsilon^*}+\frac{\mu}{2}T(\epsilon^*)^2
  =A_T+\frac{3}{2}\mu^{1/3}T^{1/3}A_T^{2/3}P_T^{2/3}.
 \]
 \item If $P_T>0$ and $\epsilon^*>D$, then $\mu T D^3<A_T P_T$, so $T^{2/3}<\frac{A_T^{2/3}P_T^{2/3}}{\mu^{2/3}D^2}$ and the fixed-point bound yields
 \[
  \regret_T^\kappa(\mathbf{u}_{1:T})
  \le A_T+GDT
  =A_T+GD\,T^{1/3}T^{2/3}
  \le A_T+\frac{G}{\mu D}\mu^{1/3}T^{1/3}A_T^{2/3}P_T^{2/3}.
 \]
\end{itemize}
Combining all cases with $\regret_T^\kappa(\mathbf{u}_{1:T})\le A_T+GDT$ gives
\[
 \regret_T^\kappa(\mathbf{u}_{1:T})
 \le A_T+\min\left\{GDT,\;\left(\frac{3}{2}+\frac{G}{\mu D}\right)\mu^{1/3}T^{1/3}A_T^{2/3}P_T^{2/3}\right\},
\]
which establishes~\eqref{eq:sc-dynamic-bound}.\jmlrQED

\end{document}